\PassOptionsToPackage{table}{xcolor}
\documentclass[numbers]{mhug}

\usepackage{multirow}
\usepackage{pifont}
\usepackage[font=footnotesize,skip=3pt,subrefformat=parens]{subcaption}
\usepackage{amsfonts}
\usepackage{algorithm}
\usepackage{algpseudocode}
\usepackage{amsthm}
\usepackage{wrapfig}

\makeatletter
\DeclareRobustCommand\onedot{\futurelet\@let@token\@onedot}
\def\@onedot{\ifx\@let@token.\else.\null\fi\xspace}
\makeatother
\providecommand{\vs}{\emph{vs}\onedot}

\newcommand{\myparagraph}[1]{\vspace{2pt} \noindent \textbf{#1}}

\newcommand{\ours}{CoBe\xspace}
\newcommand{\oursFull}{\textbf{Co}mpatibility via Task \textbf{Be}quests\xspace}

\definecolor{compatBlue}{HTML}{B4D0EC}
\definecolor{refGrey}{HTML}{7A7A74}
\definecolor{checkColor}{HTML}{254B6E}
\definecolor{crossColor}{HTML}{B45C55}
\newcommand{\cmark}{\textcolor{checkColor}{\ding{51}}}
\newcommand{\xmark}{\textcolor{crossColor}{\ding{55}}}
\newcommand{\deltaScore}[3]{\makebox[3em][r]{#1{#2#3}}}
\newcommand{\compatCell}{\cellcolor{compatBlue}}
\newcommand{\colorKey}[2]{{\setlength{\fboxsep}{1pt}\colorbox{#1}{\strut #2}}}
\newcommand{\refVal}[1]{\textcolor{refGrey}{#1}}
\newcommand{\refLabel}[1]{\textcolor{refGrey}{\textit{#1}}}
\newcommand{\plusBequests}{\hspace{0.7em}\textcolor{black!60}{+ bequests}}

\theoremstyle{plain}
\newtheorem{definition}{Definition}

\usepackage{setspace}
\title{Compatible Multimodal Continual Learning Across Model Upgrades}

\author[1]{Marco Garosi}
\author[1]{Niccolò Biondi}
\author[2]{Tatiana Tommasi}
\author[1]{Massimiliano Mancini}
\author[1,3]{Elisa Ricci}

\affiliation[1]{University of Trento}
\affiliation[2]{Politecnico di Torino}
\affiliation[3]{Fondazione Bruno Kessler}

\abstract{%
Continual learning systems are built to last, but their base models are not.
As Multimodal Large Language Models improve, deployed systems must transfer acquired capabilities to new models without original task data.
We introduce a new Continual Learning (CL) setting in which the base model is replaced mid-stream without past task data, and learning resumes.
A successful upgrade achieves a \emph{compatible replacement}: retaining acquired skills, improving general abilities over the old system, and outperforming the unadapted new model on prior tasks.
Transferring knowledge at replacement time risks propagating the forgetting accumulated by the old model.
To address this, we propose \ours, which captures behavior \emph{when each task is learned, before it can be forgotten}.
After every task, \ours writes a \emph{task bequest} of web-retrieved images, generated questions, and model answers, storing no original examples.
At replacement, training on bequests requires neither the retired model nor architectural correspondence.
Across 72 configurations (three benchmarks, eight model upgrades, three CL methods), \ours achieves 38 compatible replacements (\vs $\le$10 for baselines) and outperforms the old system in 61 cases.
}

\date{December 3, 2026}
\metadata[Contact]{\email{marco.garosi@unitn.it}}
\metadata[Code]{\url{https://github.com/marco-garosi/CoBe}}
\metadata[Website]{\url{https://cobe.marcogarosi.com}}

\begin{document}
\maketitle

\section{Introduction}
\label{sec:intro}

Multimodal Large Language Models (MLLMs) have advanced rapidly, with new and stronger versions released every few months~\cite{bai2025qwen25vltechnicalreport,bai2025qwen3,qwen35blog,zhu2025internvl3}.
Yet once deployed, they must keep up with new tasks, domains, and user needs without full retraining.
Multimodal Continual Instruction Tuning (MCIT) addresses this by adding new capabilities to a model over time,
while preserving what it has already learned~\cite{he2026continual,chen2024coin,xie2026same}.
This continual learning scheme avoids full retraining, but it binds the acquired capabilities to a single base model.
When a newer MLLM is released, these capabilities must be abandoned or relearned, which is rarely feasible: privacy regulations often restrict data retention~\cite{prabhu2023computationally,smith2021always}, and rehearsal-free MCIT methods deliberately avoid storing training examples~\cite{xie2026same,liu2026octopus}.
This raises a fundamental question: \emph{how can a continual learner outlive its base model?}

\begin{wrapfigure}{R}{0.51\linewidth}
    \centering
    \includegraphics[width=\linewidth]{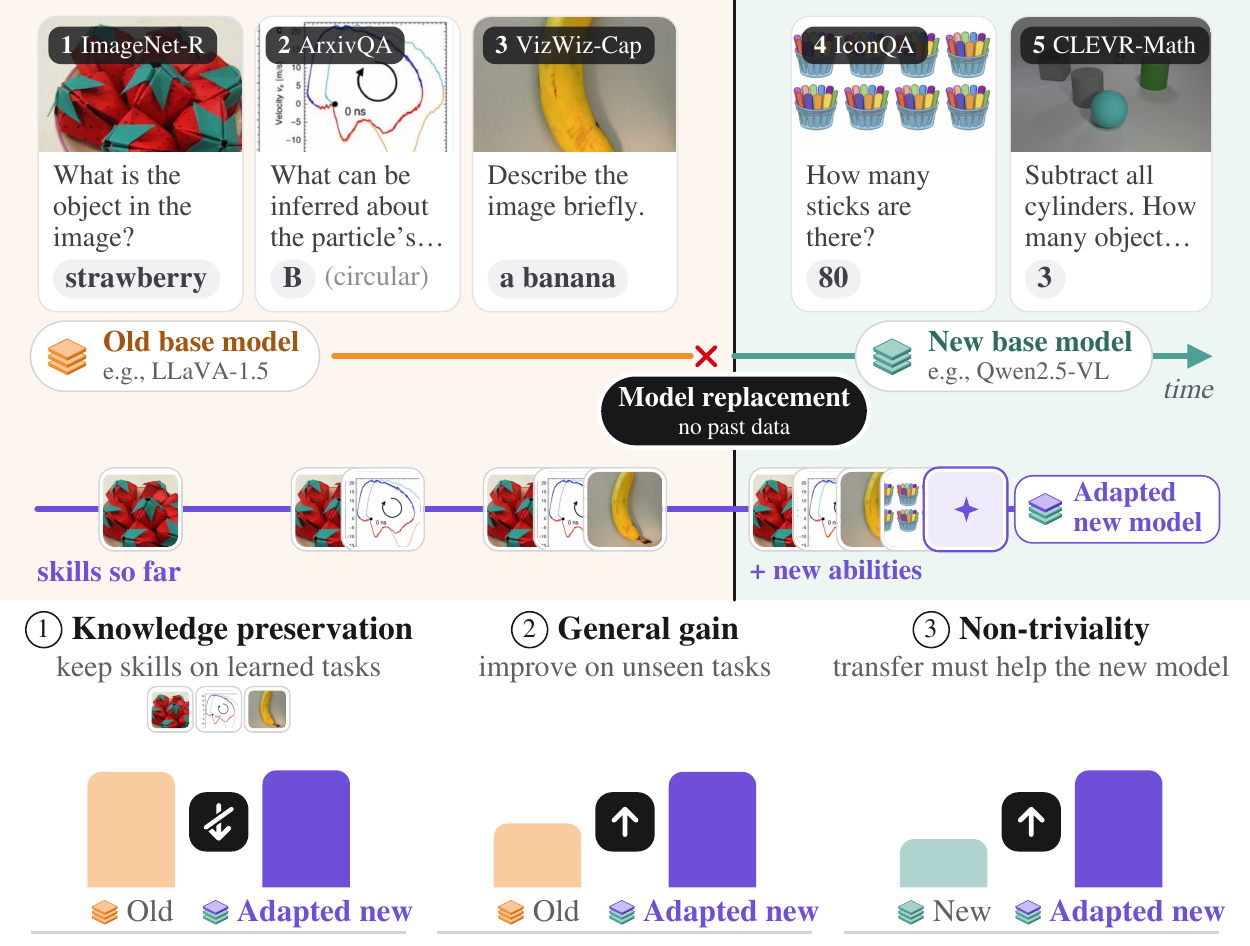}
    \caption{
        \textbf{Beyond a fixed base model.}
        \textit{Top:} the base MLLM is upgraded mid-stream,
        without past task data.
        \textit{Bottom:}
        three conditions for a compatible upgrade: \emph{knowledge preservation} (match the old system on learned tasks), \emph{general gain} (beat it on unseen tasks), and \emph{non-triviality} (beat the new MLLM alone on learned tasks).
    }
    \label{fig:teaser}
\end{wrapfigure}

To answer it, we introduce a new continual learning setting in which the base MLLM is \emph{replaced} during the task sequence without past task data, and learning continues on the new model (\cref{fig:teaser}).
We call a replacement \textit{compatible} if the resulting system satisfies \ding{172} knowledge preservation, retaining acquired capabilities; \ding{173} general gain, improving general abilities over the old system; and \ding{174} non-triviality, outperforming the new base MLLM's zero-shot performance on the learned tasks.
The last two rule out upgrades that fail to improve general abilities over the retired system, or gains that come only from a stronger base model.
We pair each condition with a metric that quantifies by how much it is satisfied or violated, thus enabling comparisons beyond binary outcomes.

Inspired by backward-compatible representation learning~\cite{shen2020towards,biondi2024stationary}, we frame compatibility on the behavior of the deployed system rather than on its internal representations, extending the concept beyond retrieval to multimodal instruction-following tasks such as visual question answering, image captioning, classification, and grounding (\cref{fig:teaser}).

Existing transfer methods across models~\cite{khan2025portllm,li2026lorasuite,wang2024translora,jung2026titok,xia2025cross} rely on adapters, usually focus only on language modality, and are
evaluated in a static scenario.
Extending these approaches to multimodal settings requires visually grounded supervision: images paired with questions and answers.
Distillation-based methods such as Trans-LoRA~\cite{wang2024translora} and TiTok~\cite{jung2026titok} cannot provide it, as they generate only text.
A further challenge arises when transfer spans a stream of tasks: the learner must retain acquired capabilities while learning new ones, despite inevitable forgetting along the way.

We argue that the key to answering our core research question lies in anticipating model replacement \emph{by design}: task behavior should be captured when the task is learned, rather than recovered a posteriori, when it needs to be transferred.
This requires persistent support that links past learning to future models, preserving acquired capabilities independently of the model that learned them.
To this end, we propose \oursFull (\ours), which builds a \emph{task bequest} after each task.
A bequest is a set of synthetic examples: images retrieved from a fixed external pool, questions generated to follow the task instructions, and answers produced by the model right after the task, before later learning can cause forgetting.
Bequests store only image indices and generated text, so no past task data is retained.
When a new base model arrives, \ours adapts it on all bequests collected so far,
and continual learning resumes.
Since transfer relies on input--output examples rather than weights,
\ours needs neither the old MLLM at replacement time nor matching architectures, hidden dimensions, or tokenizers.

We evaluate \ours on three benchmarks (UCIT~\cite{guo2025hide}, CoIN~\cite{chen2024coin}, and TriGap~\cite{tang2026prism,xie2026same}), considering eight MLLM pairs spanning version, scale, and cross-family upgrades. In the absence of existing solutions for multimodal cross-model transfer,
we introduce
the first multimodal extensions of Trans-LoRA~\cite{wang2024translora} and TiTok~\cite{jung2026titok},
and
the mapping-based baseline Linear~\cite{kari2025activation,chen2026transferring} (all using an example buffer per task), alongside
Cross-LoRA~\cite{xia2025cross},
which maps adapter weights without task data.
We then evaluate \ours and all competing baselines within three continual learning frameworks: FT-LoRA~\cite{tang2026prism}, which updates a single adapter, and CRAM~\cite{tang2026cram} and SAME~\cite{xie2026same}, which employ expert-based adapter routing.

Across the resulting 72 experimental configurations, \ours achieves the highest overall performance in 68 cases and matches or surpasses the old model's performance in 61. In contrast, even the strongest competing baselines preserve the old model's performance in only 21 configurations. More importantly, \ours satisfies all three compatibility criteria simultaneously in 38 configurations, compared with at most 10 achieved by any baseline. These results demonstrate the effectiveness and robustness of \ours across diverse model transitions and continual learning settings, highlighting its ability to preserve previously acquired capabilities while enabling seamless model replacement.

To summarize, \textbf{our main contributions} are:
\begin{itemize}
    \item We introduce continual learning across base model replacements without past data, and define compatibility on the deployed system's behavior, measured by three metrics.
    \item We propose \ours,
    which captures task behavior as a \emph{task bequest} when each task is learned, before it can be forgotten. Bequests adapt a new base model without past data, old model, or architectural correspondence, and carry over across successive replacements.
    \item On three benchmarks, eight model pairs, and three continual learning methods, \ours achieves the highest final score in 68 of 72 configurations, and is compatible in 38.
\end{itemize}

\section{Related Work}
\label{sec:related}

\myparagraph{Continual learning in MLLMs.}
Multimodal continual instruction tuning adapts an MLLM to a sequence of instruction-tuning tasks while preserving the capabilities already learned~\cite{he2026continual,chen2024coin}.
It is typically evaluated on benchmarks such as UCIT~\cite{guo2025hide}, CoIN~\cite{chen2024coin}, and TriGap~\cite{tang2026prism,xie2026same}.
Since the base model stays frozen, methods differ in how they store and protect the learned tasks in parameter-efficient modules.
Single-adapter methods separate superficial from essential forgetting~\cite{chen2025sefe}, guide gradients using previous optima~\cite{li2026multimodal}, or orthogonalize gradients without historical data~\cite{liu2026octopus}.
Related approaches learn task-specific prompts~\cite{zeng2025modalprompt} or select examples from past instruction data~\cite{maharana2025adapt}.
Expert-based methods use input-dependent routing over shared~\cite{chen2024coin,huai2025cl} or growing~\cite{yu2025progressive,zhang2025enhancing,ge2025dynamic} pools of LoRA experts.
More recent methods use activation statistics to regulate expert updates~\cite{xie2026same} and route queries without task identities through task anchors or visual centroids~\cite{guo2025hide,tang2026cram}.
These methods assume a fixed base model.
We study how to preserve acquired knowledge when that model changes during the task stream.

\myparagraph{Adapter transfer.}
\emph{Weight-space} methods transfer learned adapters between models with little or no training.
Between releases of the same model, they add the source adapter to the new release~\cite{khan2025portllm}, permute attention heads~\cite{pmlr-v267-rinaldi25a}, or map layers and heads before a short fine-tuning~\cite{li2026lorasuite}.
ReLoRA~\cite{xu2026relora} combines the old adapter with the base-model update before re-adapting on downstream data.
Cross-LoRA~\cite{xia2025cross} transfers LoRA updates between heterogeneous LLMs through aligned base-model subspaces.
LoRA-X~\cite{farhadzadeh2025lora} and ProLoRA~\cite{pmlr-v267-farhadzadeh25a} adopt similar approaches for diffusion models.

\emph{Activation-space} methods use learned representation maps~\cite{oozeer2025activation}, projections into a frozen source LoRA's activation space~\cite{kari2025activation}, or closed-form matching of Procrustes-aligned activations~\cite{rinaldi2026transporting}.
All these approaches require correspondences between weights or internal representations.

\emph{Distillation-based} methods train newly initialized target adapters on synthetic task data.
Trans-LoRA~\cite{wang2024translora} filters samples with a discriminator, while TiTok~\cite{jung2026titok} weights tokens most affected by the source adapter.
Like \ours, they supervise only model outputs, but query the source model on synthetic text at transfer time to transfer a single task rather than an entire task history.
Their evaluation mostly covers that task, leaving losses in general abilities unmeasured.

Differently, \ours builds bequests during the stream from externally retrieved images and answers before forgetting, and is evaluated on both learned and held-out tasks.

\myparagraph{Backward-compatible learning}
enables model replacement while keeping old and new features comparable.
BCT~\cite{shen2020towards} achieves this by regularizing the new model with the old model's classifier, while later methods use adversarial alignment~\cite{pan2023boundary} or stationary representations given by fixed classifiers~\cite{biondi2023cores}.
In continual visual search, compatibility is maintained during sequential fine-tuning~\cite{wan2022continual,biondi2023cl2r} and replacement by stronger pre-trained base models~\cite{biondi2024stationary} without re-indexing the gallery.
For independently trained models, post-hoc compatibility uses learned feature-space transformations~\cite{ramanujan2022forward,meng2021learning,biondi2025lambda} or deterministic linear transformations of softmax and logit outputs~\cite{ricci2026hyperspherical}.
XBT~\cite{jang2025towards} extends this approach to cross-modal retrieval.
However, these methods define compatibility on representations.
We instead define compatibility on the deployed system's task behavior (Definition~\ref{def:compat}), and transfer knowledge from all learned tasks through a single procedure without past task data.

\section{Continual Learning with Compatible Model Replacement}
\label{sec:problem_statement}
We formalize continual learning with base model replacement and define when a replacement is \textit{compatible}.

\myparagraph{Continual learning.}
We learn a sequence of tasks $\mathcal{T}_{1:T} = (\mathcal{T}_1, \dots, \mathcal{T}_T)$, where at task $t$, the task-set $\mathcal{T}_t = (\mathcal{D}_t, \mathcal{D}^{\text{test}}_t)$ consists of a training set $\mathcal{D}_t = \{(v_i, q_i, y_i)\}_{i=1}^{N_t}$, with $N_t$ visual inputs $v_i$, textual prompts $q_i$, and target responses $y_i$, and a test set $\mathcal{D}^{\text{test}}_t$.
Starting from a pre-trained MLLM with fixed parameters $\theta$, \ie, the \textit{base model}, a continual learning (CL) method $\mathcal{C}$ stores what is learned on $\mathcal{T}_{1:t}$ in trainable parameters $\Delta_t = \mathcal{C}(\theta, \Delta_{t-1}, \mathcal{D}_t)$, with $\Delta_0 = \varnothing$, yielding the adapted model $\phi_t = (\theta, \Delta_t)$.
During the continual learning process, $\mathcal{C}$ minimizes the autoregressive cross-entropy
\begin{equation}
  \mathcal{L}_{\text{cls}}(\theta, \Delta; \mathcal{D}_t) = -\mathbb{E}_{(v, q, y) \sim \mathcal{D}_t}\big[\log p_{\theta, \Delta}(y \mid v, q)\big],
  \label{eq:cl-loss}
\end{equation}
together with its own mechanisms against forgetting (\eg, regularization terms, new parameters, or routing).

\myparagraph{Model replacement.}
The standard assumption in continual learning is that the base model is fixed. However, with the frequent release of new (and more powerful) multimodal models, this is no longer the case, as an older version can lag behind on more general
capabilities.

Ideally, we want to attain the general capabilities of the new model while transferring the knowledge acquired by the old one on the sequence of seen tasks. For this reason, we target the scenario where the base model is upgraded during the learning stream (\cref{fig:teaser}). This can be a \emph{version} upgrade to a newer model of the same family (\eg, Qwen2.5-VL~\cite{bai2025qwen25vltechnicalreport} $\rightarrow$ Qwen3.5~\cite{qwen35blog}), to a larger \emph{scale} (\eg, Qwen3-VL 2B $\rightarrow$ 8B~\cite{bai2025qwen3}), or a \emph{cross-family} one to a different family (\eg, LLaVA-1.5~\cite{liu2024improved} $\rightarrow$ Qwen2.5-VL).
Note that these scenarios involve changes in representations or architecture that prevent the direct reuse of previously learned parameters.

At task $s$, let $\theta^{\text{old}}$ and $\theta^{\text{new}}$ be the two base models, and $\phi^{\text{old}}_s = (\theta^{\text{old}}, \Delta_s)$ the old adapted model at replacement.
Since the training sets of $\mathcal{T}_1, \dots, \mathcal{T}_s$ are no longer available, a \textit{transfer procedure} $\Pi$ must build trainable parameters for the new base model from the old adapted model and from auxiliary information $\mathcal{A}_s$ kept in place of the training data:
\begin{equation}
  \Delta_s^{\text{new}} = \Pi\big(\phi^{\text{old}}_s, \theta^{\text{new}}; \mathcal{A}_s\big), \qquad
  \phi^{\text{new}}_s = \big(\theta^{\text{new}}, \Delta_s^{\text{new}}\big).
  \label{eq:transfer}
\end{equation}
For instance, $\Pi$ may map $\Delta_s$ into the parameter space of $\theta^{\text{new}}$, align the internal representations of the two base models, or train $\Delta_s^{\text{new}}$ to reproduce the outputs of $\phi^{\text{old}}_s$.
Continual learning then resumes on the new base model, \ie, $\Delta_t^{\text{new}} = \mathcal{C}(\theta^{\text{new}}, \Delta^{\text{new}}_{t-1}, \mathcal{D}_t)$ for $t > s$.

\myparagraph{Compatible replacement.}
A replacement is successful if it (i) preserves the knowledge acquired on $\mathcal{T}_{1:s}$, (ii) improves general abilities over the old model, and (iii) outperforms the new base model alone, \ie, zero-shot, (\cref{fig:teaser}).
We compare models on two groups of tasks.
Let $M_k(\phi)$ be the accuracy of a model $\phi$ on $\mathcal{D}^{\text{test}}_k$, and $M_{1:s}(\phi)$ its average over the tasks $\mathcal{T}_1, \dots, \mathcal{T}_s$, which we call \textit{inherited} since the new model acquires them without their training data.
Let $M_{\mathcal{H}}(\phi)$ be the accuracy on a held-out suite $\mathcal{H}$ of unseen tasks, disjoint from the stream and unavailable to $\Pi$.
Inspired by the empirical criterion of BCT~\cite{shen2020towards}, which compares the old and new models through their representations in retrieval, we propose the following definition:
\begin{definition}[Compatible base model replacement]\leavevmode\label{def:compat} Let $\phi^{\text{old}}_s$ be the old base model adapted on $\mathcal{T}_{1:s}$, $\phi^{\text{new}}_s$ the new base model with the trainable parameters produced by $\Pi$, and $\phi^{\text{new}}_0 = (\theta^{\text{new}}, \varnothing)$ its zero-shot counterpart.
Replacing $\phi^{\text{old}}_s$ with $\phi^{\text{new}}_s$ is \emph{compatible} if the following three conditions hold simultaneously:
\begin{subequations}
\label{eq:compat}
\begin{align}
  M_{1:s}(\phi^{\text{new}}_s) &\ge M_{1:s}(\phi^{\text{old}}_s), \label{eq:compat-a}\\
  M_{\mathcal{H}}(\phi^{\text{new}}_s) &> M_{\mathcal{H}}(\phi^{\text{old}}_s), \label{eq:compat-b}\\
  M_{1:s}(\phi^{\text{new}}_s) &> M_{1:s}(\phi^{\text{new}}_0). \label{eq:compat-c}
\end{align}
\end{subequations}
\end{definition}
The three conditions are complementary.
\emph{Knowledge preservation}~\eqref{eq:compat-a} requires no loss on the inherited tasks; equality suffices, since $\phi^{\text{old}}_s$ is the reference for them.
This condition alone is trivially met by not replacing the old model at all.
\emph{General gain}~\eqref{eq:compat-b} excludes this case by requiring a strict improvement on the unseen tasks of $\mathcal{H}$, which motivates the upgrade.
Conditions~\eqref{eq:compat-a} and~\eqref{eq:compat-b} can still hold without any transfer, \ie, with ${\Delta}_s^{\text{new}} = \varnothing$, when $\theta^{\text{new}}$ is already strong on $\mathcal{T}_{1:s}$.
\emph{Non-triviality}~\eqref{eq:compat-c} excludes this case by requiring $\phi^{\text{new}}_s$ to outperform $\phi^{\text{new}}_0$ on the inherited task-sets, which isolates the contribution of $\Pi$.
Importantly, evaluating compatibility immediately after replacement and before learning $\mathcal{T}_{s+1}$ isolates the contribution of $\Pi$ from the subsequent forgetting induced by $\mathcal{C}$.

\subsection{Metrics}
\label{sec:metrics}

We evaluate a replacement at two points of the learning stream.
At replacement, we measure how far each condition of \cref{def:compat} is met, to assess the transfer procedure $\Pi$ in isolation.
At the end of the stream, we measure how well the new model keeps learning the later tasks without forgetting.

\myparagraph{At replacement.}
Each condition of \cref{def:compat} becomes a metric by taking the difference between its two sides:
\begin{subequations}
\label{eq:metrics}
\begin{align}
  P_s &= M_{1:s}(\phi^{\text{new}}_s) - M_{1:s}(\phi^{\text{old}}_s), \label{eq:metrics-p}\\
  G_s &= M_{\mathcal{H}}(\phi^{\text{new}}_s) - M_{\mathcal{H}}(\phi^{\text{old}}_s), \label{eq:metrics-g}\\
  N_s &= M_{1:s}(\phi^{\text{new}}_s) - M_{1:s}(\phi^{\text{new}}_0). \label{eq:metrics-n}
\end{align}
\end{subequations}
The replacement is \emph{compatible} when $P_s \ge 0$, $G_s > 0$, and $N_s > 0$.
Beyond this binary decision, the metrics measure how much knowledge the new model preserves ($P_s$), how much general ability it gains ($G_s$), and how much the transfer adds to the new base model alone ($N_s$), which allows comparing transfer procedures.

\myparagraph{At the end of the stream.}
Compatibility at replacement does not guarantee that the new model keeps learning without forgetting.
We therefore also evaluate the final model $\phi^{\text{new}}_T$.
We report two standard metrics.
The \textit{last accuracy}~\cite{tang2026prism} is the accuracy of the final model averaged over all tasks:
\begin{equation}
  \text{Acc} = M_{1:T}(\phi^{\text{new}}_T).
  \label{eq:avg}
\end{equation}
The \textit{backward transfer}~\cite{lopez2017gradient} measures how much the accuracy on each task changes between the moment the task is learned and the end of the stream:
\begin{equation}
  \text{BWT} = \frac{1}{T-1}\sum_{k=1}^{T-1}\big(M_k(\phi^{\text{new}}_T) - M_k(\phi_k)\big),
  \label{eq:bwt}
\end{equation}
where $\phi_k$ is the model deployed right after learning task $k$, \ie, the old adapted model $\phi^{\text{old}}_k$ for $k \le s$ and the new one $\phi^{\text{new}}_k$ for $k > s$.
Negative values indicate forgetting.

\section{Method}
\label{sec:method}

\begin{figure*}[t]
  \centering
  \includegraphics[width=\linewidth]{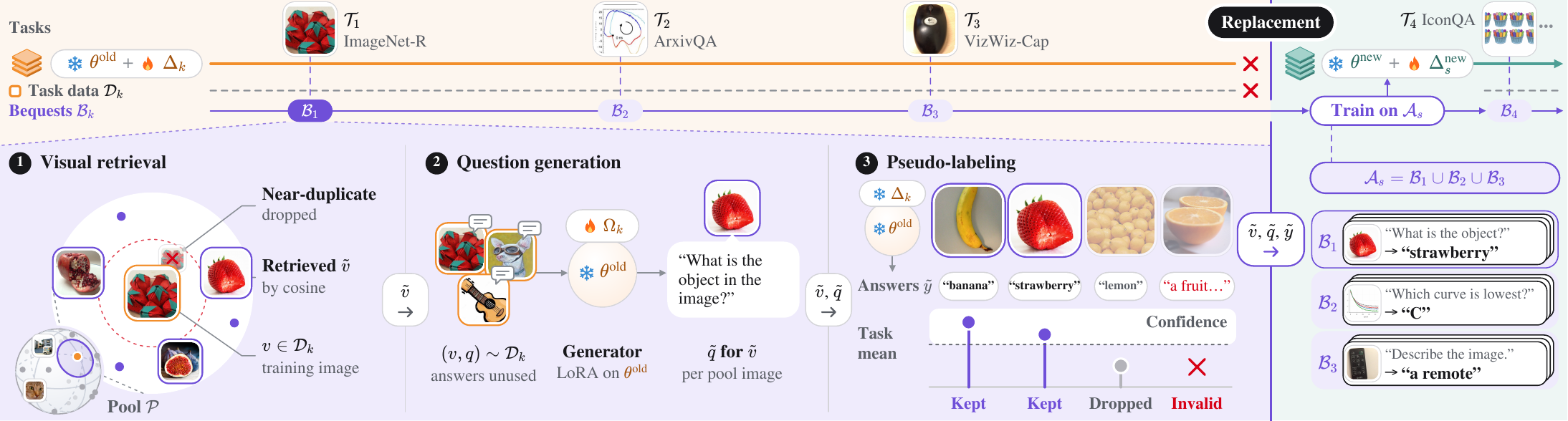}
  \caption{
  \textbf{Overview of \ours.}
Continual learning stream on UCIT~\cite{guo2025hide} replacing base model $\theta^{\text{old}}$ with $\theta^{\text{new}}$ at $s=3$.
After each task $k$, we build a bequest $\mathcal{B}_k$ (bottom, $k=2$): \ding{182}~retrieve images similar to $\mathcal{D}_k$ from pool $\mathcal{P}$, \ding{183}~generate questions with $\Omega_k$, and \ding{184}~pseudo-label them with $\phi^{\text{old}}_k$, keeping confident answers.
At replacement (right), we train adapters $\Delta^{\text{new}}_s$ for $\theta^{\text{new}}$ on $\mathcal{A}_s = \mathcal{B}_1 \cup \mathcal{B}_2 \cup \mathcal{B}_3$, then resume CL.
  }
  \label{fig:method}
\end{figure*}

We introduce \oursFull (\ours), which transfers the knowledge acquired on $\mathcal{T}_{1:s}$ to the new base model through the \emph{behavior} of the old adapted model rather than through its parameters.
The parameters $\Delta_s$ are tied to $\theta^{\text{old}}$ and cannot be reused on $\theta^{\text{new}}$ (\cref{sec:problem_statement}).
The behavior they induce, \ie, the responses of the adapted model to task inputs, is instead expressed in the input and output space shared by both models (images, prompts, and text), and is therefore independent of the architecture.
For each task, \ours collects inputs that resemble those of the task, labels them with the responses of the adapted model right after it learned the task, \ie, pseudo-labels, and trains the new base model to reproduce them.
This is inspired by pseudo-rehearsal~\cite{robins1995catastrophic}, in which a network rehearses on its own pseudo-labels of random inputs to reduce forgetting.
In \ours, the pseudo-labels supervise a different network, and the inputs are chosen to resemble each task.

Pseudo-labels cannot be collected at replacement: by then, the training data of earlier tasks are no longer available, and the old adapted model may have forgotten them.
\ours therefore operates in two stages (\cref{fig:method}).
After each task, while its training data are still available, we prepare a \emph{task bequest}, \ie, a set of pseudo-labeled exemplars kept in place of the training data (\cref{sec:method:step-1}).
At replacement, we train the parameters $\Delta^{\text{new}}_s$ of the new base model on the accumulated bequests, and then resume continual learning (\cref{sec:method:step-2}).

\subsection{Task Bequest Preparation}
\label{sec:method:step-1}

At the end of task $k$, we build the task bequest (\cref{fig:method}, bottom), a set of $n_k$ \emph{behavioral exemplars} that will transfer $\mathcal{T}_k$ to the new base model at replacement:
\begin{equation}
\label{eq:task_capsule}
\mathcal{B}_k = \big\{(\tilde{v}_i, \tilde{q}_i, \tilde{y}_i)\big\}_{i=1}^{n_k},
\end{equation}
where $\tilde{v}_i$ is an image retrieved from an external pool $\mathcal{P}$, $\tilde{q}_i$ a question generated for it to follow the task instructions, and $\tilde{y}_i$ its pseudo-label, \ie, the response of the adapted model $\phi^{\text{old}}_k$ to $(\tilde{v}_i, \tilde{q}_i)$.
Each exemplar mirrors a training triplet $(v, q, y)$ of $\mathcal{D}_k$, with every element replaced by a surrogate. The training set $\mathcal{D}_k$ is used only to build the bequest and is discarded afterwards.
It guides the choice of images and questions, so that they approximate the inputs of the task, while the pseudo-labels record how $\phi^{\text{old}}_k$ responds to them.

\myparagraph{\ding{182} Visual retrieval.} The training images $v \in \mathcal{D}_k$ cannot be retained, so we replace them with similar images $\tilde{v}$ from an external pool $\mathcal{P}$: a fixed collection of web-scale images that remains accessible throughout the stream, and whose annotations we do not use~\cite{garosi2025compositional}.
For each training image $v$, we retrieve its $p$ nearest neighbors in $\mathcal{P}$ by the cosine similarity of DINOv2 features~\cite{oquab2023dinov2}.
Among these candidates, we discard repeated images and near-duplicates.
We then fill the budget of $n_k$ images rank by rank: first the nearest neighbor of every training image, then the second, and so on, so that the bequest covers the whole task even when the budget is small.
When the training answers come from a fixed vocabulary (\eg, class names),
the budget is instead split across answers in proportion to their frequency in $\mathcal{D}_k$.

\myparagraph{\ding{183} Question generation.}
Retrieved images come without task instructions, which may be fixed across a task (\eg, ``What is the object in the image?'' in ImageNet-R~\cite{hendrycks2021many}) or specific to each image (\eg, ``Are there fewer pairs of socks than pairs of shoes?'' in IconQA~\cite{lu2021iconqa}).
We cover both cases with a question generator, a LoRA adapter~\cite{hu2021lora} $\Omega_k$ on the pre-trained old base model $\theta^{\text{old}}$, trained to output the task question $q$ of each image $v \in \mathcal{D}_k$ given a fixed prompt $c$:
\begin{equation}
\label{eq:question_objective}
\mathcal{L}_{\text{question}} =
-\mathbb{E}_{(v, q) \sim \mathcal{D}_k}
\big[\log p_{\theta^{\text{old}}, \Omega_k}(q \mid v, c)\big].
\end{equation}
The target question includes the answer options and the answer-format instruction, but never the answer: the generator learns to ask task questions, not to solve them.
It therefore does not need the task knowledge in $\Delta_k$ and is trained on $\theta^{\text{old}}$ alone.
With a fixed question, the generator learns to reproduce it; with image-specific questions, it learns to write a question about the given image.
We sample one question $\tilde{q}_i$ for each retrieved image $\tilde{v}_i$, then discard the generator.

\myparagraph{\ding{184} Pseudo-labeling.}
We label each pair $(\tilde{v}_i, \tilde{q}_i)$ with the response of $\phi^{\text{old}}_k$, the old base model adapted on $\mathcal{T}_{1:k}$, using the same prompt and decoding settings as at evaluation.
We label right after task $k$, when the adapted model has just learned it.
At replacement, $\phi^{\text{old}}_s$ has also learned $\mathcal{T}_{k+1:s}$ and may have partly forgotten $\mathcal{T}_k$; labeling with it would propagate this forgetting to the new base model (see \cref{tab:bequest-ucit}).

MLLMs can learn from pseudo-labels, but are sensitive to imperfect ones~\cite{Garosi_2026_CVPR}.
We therefore filter the pseudo-labels in two steps.
First, since pool images have no task labels, we cannot check whether a pseudo-label is correct, only whether it is a valid answer to its question: an answer to a multiple-choice question must name one of its options, an answer in a fixed-vocabulary task must belong to the training vocabulary, and no answer may be empty or truncated (\cref{sec:supp:bequests}).
Second, among the valid pseudo-labels, we keep those on which $\phi^{\text{old}}_k$ is most confident, \ie, whose mean token log-probability is above the average over the task.
We compute this average separately for multiple-choice questions and for all other questions, since a single option letter and a long free-form answer have log-probabilities on different scales.
The retained triplets form the bequest $\mathcal{B}_k$ in \cref{eq:task_capsule}.

\subsection{Base Model Replacement}
\label{sec:method:step-2}

When $\theta^{\text{new}}$ arrives after task $s$ (\cref{fig:method}, right), \ours instantiates the transfer procedure $\Pi$ in \cref{eq:transfer} with the auxiliary information $\mathcal{A}_s = \mathcal{B}_1 \cup \dots \cup \mathcal{B}_s$.
Since task knowledge is stored in the pseudo-labels, $\Pi$ does not use $\phi^{\text{old}}_s$.
We learn new adapters ${\Delta}^\text{new}_s$ on the frozen $\theta^{\text{new}}$ by applying a continual learning method $\mathcal{C}$ to the bequests in place of the training sets $\mathcal{D}_{1:s}$, either as $s$ sequential tasks, ${\Delta}^\text{new}_k = \mathcal{C}(\theta^{\text{new}}, {\Delta}^\text{new}_{k-1}, \mathcal{B}_k)$ with ${\Delta}^\text{new}_0 = \varnothing$, or as a single task, ${\Delta}^\text{new}_s = \mathcal{C}(\theta^{\text{new}}, \varnothing, \mathcal{A}_s)$, depending on the method (\cref{sec:supp:algorithm,sec:supp:implementation}).
In both cases, $\mathcal{C}$ minimizes the cross-entropy in \cref{eq:cl-loss} with the pseudo-labels $\tilde{y}$ as targets and applies the same mechanisms against forgetting as on the training sets (\eg, regularization terms, new parameters, or routing).
We train on a fixed number of exemplars from $\mathcal{A}_s$, split equally among the inherited tasks; if a bequest is too small, the missing exemplars are drawn from the other bequests.

The new model thus relearns $\mathcal{T}_{1:s}$ without their training data, because each bequest $\mathcal{B}_k$ approximates both the input distribution of $\mathcal{T}_k$, through its images and questions, and the responses of $\phi^{\text{old}}_k$ to these inputs, through its pseudo-labels.
By training on the bequests, the new base model learns the behavior that the old adapted model had on each inherited task, and this behavior, unlike the parameters $\Delta_s$, transfers across base models.
Since bequests contain only images and text, rendered with the chat template and tokenizer of $\theta^{\text{new}}$, transfer requires no correspondence between the layers, hidden dimensions, or tokenizers of the two models.

Continual learning then resumes from $\phi^{\text{new}}_s$ on $\mathcal{T}_{s+1:T}$ according to the continual learning method $\mathcal{C}$.
Bequests are not replayed, so continual learning remains rehearsal-free with respect to the original task data.

\section{Experiments}
\label{sec:experiments}

In this section, we present an extensive evaluation of \ours.
We first describe the experimental setup (\cref{sec:experiments:setup}) and present results across different configurations (\cref{sec:experiments:results}).
We then conduct ablation studies (\cref{sec:experiments:ablations}).
Implementation details and full results are in \cref{sec:supp:implementation,sec:supp:detailed-results}.

\newlength{\scoreColWidth}
\begin{table*}[t]
\centering
\caption{
    \textbf{Mid-stream model replacement.}
    Last accuracy (Acc) across 8 model pairs, 3 benchmarks, and 3 CL methods.
    Grey rows continue the old model without replacement.
    \colorKey{compatBlue}{Blue}: compatible at replacement (\cref{def:compat}).
    ``Compatibility'' counts blue cells and ``Wins'' counts scores at or above the old model (out of 24 per CL method).
    Linear, Trans-LoRA, and TiTok store 256 task samples per task; Cross-LoRA and \ours retain none.
    We highlight \textbf{best} and \underline{second best} transfer scores within each CL block.
    Extended results are in \cref{sec:supp:detailed-results}.
}
\label{tab:swap-perpair}
\scriptsize
\setlength{\tabcolsep}{2.8pt}
\settowidth{\scoreColWidth}{\textbf{00.0}}
\resizebox{\textwidth}{!}{%
\begin{tabular}{c@{\hspace{3pt}}l@{\hspace{9pt}}*{3}{>{\centering\arraybackslash}p{\scoreColWidth}}@{\hspace{9pt}}*{3}{>{\centering\arraybackslash}p{\scoreColWidth}}@{\hspace{9pt}}*{3}{>{\centering\arraybackslash}p{\scoreColWidth}}@{\hspace{9pt}}*{3}{>{\centering\arraybackslash}p{\scoreColWidth}}@{\hspace{9pt}}*{3}{>{\centering\arraybackslash}p{\scoreColWidth}}@{\hspace{9pt}}*{3}{>{\centering\arraybackslash}p{\scoreColWidth}}@{\hspace{9pt}}*{3}{>{\centering\arraybackslash}p{\scoreColWidth}}@{\hspace{9pt}}*{3}{>{\centering\arraybackslash}p{\scoreColWidth}}@{\hspace{6pt}}c@{\hspace{6pt}}c}
\toprule
 &  & \multicolumn{9}{@{}c@{\hspace{9pt}}}{\textit{Version upgrade}} & \multicolumn{6}{@{}c@{\hspace{9pt}}}{\textit{Scale upgrade}} & \multicolumn{9}{@{}c@{\hspace{9pt}}}{\textit{Cross-family upgrade}} &  &  \\
\cmidrule(l{.5em}r{\dimexpr 9pt+.5em\relax}){3-11} \cmidrule(l{.5em}r{\dimexpr 9pt+.5em\relax}){12-17} \cmidrule(l{.5em}r{\dimexpr 9pt+.5em\relax}){18-26}
 & Old model & \multicolumn{3}{@{}c@{\hspace{9pt}}}{\makebox[0pt]{Qwen2.5-VL 7B}} & \multicolumn{3}{@{}c@{\hspace{9pt}}}{\makebox[0pt]{Qwen2.5-VL 7B}} & \multicolumn{3}{@{}c@{\hspace{9pt}}}{\makebox[0pt]{Gemma 3 4B}} & \multicolumn{3}{@{}c@{\hspace{9pt}}}{\makebox[0pt]{Qwen3-VL 2B}} & \multicolumn{3}{@{}c@{\hspace{9pt}}}{\makebox[0pt]{Gemma 4 E4B}} & \multicolumn{3}{@{}c@{\hspace{9pt}}}{\makebox[0pt]{LLaVA-1.5 7B}} & \multicolumn{3}{@{}c@{\hspace{9pt}}}{\makebox[0pt]{LLaVA-1.5 7B}} & \multicolumn{3}{@{}c@{\hspace{9pt}}}{\makebox[0pt]{Gemma 3 4B}} &  &  \\
 & New model & \multicolumn{3}{@{}c@{\hspace{9pt}}}{\makebox[0pt]{Qwen3-VL 8B}} & \multicolumn{3}{@{}c@{\hspace{9pt}}}{\makebox[0pt]{Qwen3.5 9B}} & \multicolumn{3}{@{}c@{\hspace{9pt}}}{\makebox[0pt]{Gemma 4 E4B}} & \multicolumn{3}{@{}c@{\hspace{9pt}}}{\makebox[0pt]{Qwen3-VL 8B}} & \multicolumn{3}{@{}c@{\hspace{9pt}}}{\makebox[0pt]{Gemma 4 12B}} & \multicolumn{3}{@{}c@{\hspace{9pt}}}{\makebox[0pt]{InternVL 7B}} & \multicolumn{3}{@{}c@{\hspace{9pt}}}{\makebox[0pt]{Qwen2.5-VL 7B}} & \multicolumn{3}{@{}c@{\hspace{9pt}}}{\makebox[0pt]{Qwen3.5 9B}} &  &  \\
\cmidrule(l{.5em}r{\dimexpr 9pt+.5em\relax}){3-5} \cmidrule(l{.5em}r{\dimexpr 9pt+.5em\relax}){6-8} \cmidrule(l{.5em}r{\dimexpr 9pt+.5em\relax}){9-11} \cmidrule(l{.5em}r{\dimexpr 9pt+.5em\relax}){12-14} \cmidrule(l{.5em}r{\dimexpr 9pt+.5em\relax}){15-17} \cmidrule(l{.5em}r{\dimexpr 9pt+.5em\relax}){18-20} \cmidrule(l{.5em}r{\dimexpr 9pt+.5em\relax}){21-23} \cmidrule(l{.5em}r{\dimexpr 9pt+.5em\relax}){24-26}
\multirow{-4}{*}[6pt]{\smash{\rotatebox[origin=c]{90}{CL method}}} & \begin{tabular}[c]{@{}l@{}}Transfer\\method\end{tabular} & \rotatebox[origin=c]{90}{UCIT} & \rotatebox[origin=c]{90}{CoIN} & \rotatebox[origin=c]{90}{TriGap} & \rotatebox[origin=c]{90}{UCIT} & \rotatebox[origin=c]{90}{CoIN} & \rotatebox[origin=c]{90}{TriGap} & \rotatebox[origin=c]{90}{UCIT} & \rotatebox[origin=c]{90}{CoIN} & \rotatebox[origin=c]{90}{TriGap} & \rotatebox[origin=c]{90}{UCIT} & \rotatebox[origin=c]{90}{CoIN} & \rotatebox[origin=c]{90}{TriGap} & \rotatebox[origin=c]{90}{UCIT} & \rotatebox[origin=c]{90}{CoIN} & \rotatebox[origin=c]{90}{TriGap} & \rotatebox[origin=c]{90}{UCIT} & \rotatebox[origin=c]{90}{CoIN} & \rotatebox[origin=c]{90}{TriGap} & \rotatebox[origin=c]{90}{UCIT} & \rotatebox[origin=c]{90}{CoIN} & \rotatebox[origin=c]{90}{TriGap} & \rotatebox[origin=c]{90}{UCIT} & \rotatebox[origin=c]{90}{CoIN} & \rotatebox[origin=c]{90}{TriGap} & \multirow{-4}{*}[6pt]{\smash{\rotatebox[origin=c]{90}{Compatibility}}} & \multirow{-4}{*}[6pt]{\rotatebox[origin=c]{90}{Wins}} \\
\midrule
\multirow{6}{*}{\rotatebox[origin=c]{90}{FT-LoRA}} & \refLabel{Old model} & \refVal{77.5} & \refVal{66.5} & \refVal{71.6} & \refVal{77.5} & \refVal{66.5} & \refVal{71.6} & \refVal{61.8} & \refVal{49.5} & \refVal{57.5} & \refVal{74.5} & \refVal{69.1} & \refVal{66.4} & \refVal{63.5} & \refVal{49.6} & \refVal{62.1} & \refVal{63.8} & \refVal{60.3} & \refVal{42.8} & \refVal{63.8} & \refVal{60.3} & \refVal{42.8} & \refVal{61.8} & \refVal{49.5} & \refVal{57.5} &  &  \\
 & Linear & 65.4 & 63.4 & 66.0 & 66.6 & \textbf{68.2} & 68.0 & 16.1 & 31.6 & 13.6 & 65.4 & 67.8 & 66.0 & 62.7 & 26.1 & 31.4 & 54.2 & 56.3 & \underline{39.0} & 67.2 & 14.0 & 51.5 & 5.4 & 0.0 & 4.2 & 0 & 3 \\
 & Cross-LoRA & \underline{67.2} & 68.8 & 69.2 & \underline{67.2} & 67.6 & 69.9 & 57.2 & \underline{43.9} & 56.0 & \underline{66.9} & 68.8 & 69.3 & \underline{64.7} & \underline{54.1} & \underline{62.3} & 54.8 & \underline{57.0} & 38.9 & 70.4 & 61.3 & \compatCell \textbf{70.0} & \underline{67.3} & \compatCell 67.7 & \underline{70.5} & 2 & 12 \\
 & Trans-LoRA & 66.1 & \underline{69.2} & \underline{69.4} & \underline{67.2} & \underline{67.8} & \underline{70.9} & \compatCell \underline{57.4} & 43.5 & 56.6 & 65.1 & \underline{69.2} & \compatCell \underline{69.4} & 61.6 & 42.7 & 61.3 & \underline{57.1} & 56.6 & 38.5 & \underline{70.8} & \compatCell 64.1 & \compatCell 67.7 & 66.9 & 67.3 & \compatCell 69.3 & 5 & 10 \\
 & TiTok & 66.8 & 67.2 & 69.0 & 66.8 & 66.5 & 69.9 & 57.1 & 38.8 & \underline{56.7} & 64.1 & 68.5 & 65.3 & 63.5 & 50.0 & 61.9 & 50.6 & \underline{57.0} & 38.1 & 70.5 & \underline{64.7} & 65.4 & 67.1 & \underline{67.9} & 69.6 & 0 & 10 \\
 & \textbf{\ours} & \compatCell \textbf{77.9} & \compatCell \textbf{75.1} & \textbf{69.8} & \compatCell \textbf{75.0} & \compatCell 66.7 & \compatCell \textbf{72.0} & \compatCell \textbf{63.9} & \compatCell \textbf{54.1} & \textbf{58.2} & \compatCell \textbf{77.9} & \compatCell \textbf{74.3} & \compatCell \textbf{69.6} & \compatCell \textbf{70.9} & \compatCell \textbf{58.4} & \textbf{64.2} & \textbf{67.2} & \textbf{60.4} & \textbf{39.2} & \compatCell \textbf{78.9} & \compatCell \textbf{71.1} & \compatCell \underline{69.7} & \compatCell \textbf{75.9} & \compatCell \textbf{69.1} & \compatCell \textbf{72.2} & 18 & 21 \\
\midrule
\multirow{6}{*}{\rotatebox[origin=c]{90}{CRAM}} & \refLabel{Old model} & \refVal{84.5} & \refVal{74.1} & \refVal{73.2} & \refVal{84.5} & \refVal{74.1} & \refVal{73.2} & \refVal{79.9} & \refVal{56.0} & \refVal{63.0} & \refVal{84.6} & \refVal{71.1} & \refVal{69.7} & \refVal{81.1} & \refVal{65.7} & \refVal{68.8} & \refVal{75.5} & \refVal{65.3} & \refVal{48.3} & \refVal{75.5} & \refVal{65.3} & \refVal{48.3} & \refVal{79.9} & \refVal{56.0} & \refVal{63.0} &  &  \\
 & Linear & 48.3 & 49.1 & 35.5 & \underline{68.5} & 68.8 & 67.6 & 35.0 & 46.0 & 21.6 & \underline{73.0} & 68.2 & 68.4 & 52.9 & 36.8 & 57.7 & 57.4 & 57.1 & 38.9 & 44.1 & 21.0 & 21.3 & 23.1 & 10.3 & 18.2 & 0 & 0 \\
 & Cross-LoRA & \underline{68.6} & 67.2 & 51.3 & 66.5 & 67.8 & 51.3 & \underline{60.6} & 56.0 & 42.4 & 68.5 & 67.2 & 51.4 & \underline{61.1} & 58.1 & 37.0 & \underline{57.9} & 55.8 & 36.6 & \underline{66.1} & 62.7 & 52.8 & \underline{66.3} & 67.8 & 49.2 & 0 & 3 \\
 & Trans-LoRA & 65.5 & \underline{70.2} & \underline{71.3} & 65.5 & \underline{68.9} & \underline{72.7} & 57.9 & \underline{62.3} & \underline{60.9} & 62.5 & \underline{70.4} & \compatCell \textbf{71.5} & 57.9 & 62.3 & 58.4 & 56.3 & \underline{57.4} & \underline{42.7} & 64.0 & \underline{67.5} & \compatCell \textbf{63.4} & 62.3 & \underline{68.5} & \compatCell \underline{70.9} & 3 & 6 \\
 & TiTok & 62.9 & 64.5 & 66.3 & 48.0 & 68.0 & 68.9 & 59.4 & 54.0 & 57.7 & 64.5 & 67.0 & 63.2 & 51.6 & \underline{63.0} & \underline{63.0} & 48.3 & 57.2 & 38.8 & 45.1 & 53.3 & 54.0 & 60.1 & 61.6 & 64.3 & 0 & 3 \\
 & \textbf{\ours} & \compatCell \textbf{85.5} & \textbf{75.2} & \textbf{71.6} & \compatCell \textbf{85.8} & \textbf{76.6} & \compatCell \textbf{73.8} & \textbf{80.3} & \textbf{65.1} & \textbf{63.4} & \textbf{85.5} & \textbf{74.5} & \compatCell \underline{71.2} & \textbf{82.4} & \textbf{69.6} & \textbf{67.3} & \textbf{78.0} & \textbf{63.8} & \textbf{43.2} & \compatCell \textbf{84.3} & \compatCell \textbf{70.6} & \compatCell \underline{60.6} & \compatCell \textbf{86.1} & \compatCell \textbf{73.6} & \compatCell \textbf{71.5} & 10 & 20 \\
\midrule
\multirow{6}{*}{\rotatebox[origin=c]{90}{SAME}} & \refLabel{Old model} & \refVal{83.5} & \refVal{77.4} & \refVal{73.7} & \refVal{83.5} & \refVal{77.4} & \refVal{73.7} & \refVal{77.6} & \refVal{70.1} & \refVal{61.2} & \refVal{82.7} & \refVal{77.0} & \refVal{69.5} & \refVal{79.7} & \refVal{75.0} & \refVal{68.2} & \refVal{74.4} & \refVal{69.9} & \refVal{49.1} & \refVal{74.4} & \refVal{69.9} & \refVal{49.1} & \refVal{77.6} & \refVal{70.1} & \refVal{61.2} &  &  \\
 & Linear & 69.0 & 67.3 & 65.4 & 59.1 & 69.2 & 68.1 & 36.5 & 41.8 & 27.7 & 74.9 & 68.5 & 69.4 & \underline{73.0} & 59.2 & 61.9 & 58.2 & 57.1 & 37.6 & 68.2 & 64.8 & 47.5 & 11.3 & 3.9 & 12.2 & 0 & 0 \\
 & Cross-LoRA & 72.3 & 68.6 & 49.9 & 72.3 & 69.4 & 65.1 & 60.2 & 61.1 & 48.3 & 71.8 & 68.2 & 52.2 & 66.4 & 63.7 & 40.3 & 58.5 & 56.4 & 34.0 & 70.5 & 63.6 & 54.6 & 73.1 & 69.7 & 63.6 & 0 & 2 \\
 & Trans-LoRA & \underline{76.3} & \underline{73.5} & \underline{72.0} & \underline{76.3} & \underline{72.1} & \underline{74.0} & \underline{69.6} & \underline{63.1} & \underline{59.4} & \underline{76.6} & \underline{73.1} & \compatCell \underline{71.5} & 68.9 & \underline{66.8} & 57.3 & \underline{65.0} & \underline{59.8} & \underline{42.3} & \underline{73.2} & \underline{68.9} & \compatCell \underline{67.6} & \underline{76.6} & \underline{72.2} & \underline{69.6} & 2 & 5 \\
 & TiTok & 70.2 & 71.0 & 69.4 & 54.5 & 67.7 & 69.1 & 60.3 & 56.1 & 58.1 & 73.8 & 71.2 & 67.2 & 56.1 & 65.1 & \underline{62.1} & 58.0 & 57.5 & 40.8 & 49.7 & 55.7 & 55.3 & 71.4 & 65.7 & 66.7 & 0 & 2 \\
 & \textbf{\ours} & \compatCell \textbf{83.7} & \textbf{79.1} & \textbf{72.7} & \compatCell \textbf{83.9} & \textbf{80.4} & \compatCell \textbf{74.5} & \textbf{78.6} & \textbf{71.1} & \textbf{63.3} & \textbf{83.2} & \textbf{79.1} & \compatCell \textbf{72.3} & \textbf{80.8} & \textbf{75.3} & \textbf{66.2} & \textbf{75.4} & \textbf{67.7} & \textbf{44.2} & \compatCell \textbf{82.7} & \compatCell \textbf{75.9} & \compatCell \textbf{69.0} & \compatCell \textbf{84.6} & \compatCell \textbf{80.1} & \compatCell \textbf{73.7} & 10 & 20 \\
\bottomrule
\end{tabular}%
}
\end{table*}

\subsection{Experimental Setup}
\label{sec:experiments:setup}

\myparagraph{Benchmarks and protocol.}
We evaluate on UCIT~\cite{guo2025hide}, CoIN~\cite{chen2024coin}, and TriGap~\cite{tang2026prism,xie2026same}, three multimodal continual instruction-tuning benchmarks with $T=6, 8, 10$ tasks, respectively, covering natural images, documents, charts, and specialized domains. We replace the base model at $s=T/2$.

\myparagraph{Models and continual learning.}
We consider eight model pairs spanning version, scale, and cross-family upgrades, with 2B--12B models: Qwen2.5-VL~\cite{bai2025qwen25vltechnicalreport}, 3-VL~\cite{bai2025qwen3}, and 3.5~\cite{qwen35blog}; Gemma 3~\cite{team2025gemma} and 4~\cite{team2026gemma}; LLaVA-1.5~\cite{liu2024improved}; and InternVL-Chat~\cite{chen2024internvl}.
For each pair, we run the protocol with three rehearsal-free continual learning (CL) methods that span the main adapter-based designs: FT-LoRA~\cite{tang2026prism}, the standard baseline that sequentially updates a single adapter, as well as CRAM~\cite{tang2026cram} and SAME~\cite{xie2026same}, two
state-of-the-art methods that route among LoRA experts.
Combining three benchmarks, eight model pairs, and three CL methods yields 72 experimental configurations for each transfer approach.

\myparagraph{Transfer baselines.}
We select four baselines to compare \ours with alternative approaches to transferring acquired knowledge.
Our Linear baseline, inspired by~\cite{kari2025activation,chen2026transferring}, and Cross-LoRA~\cite{xia2025cross} test whether existing adapters can be reused directly instead of transferring knowledge through bequests.
Trans-LoRA~\cite{wang2024translora} and TiTok~\cite{jung2026titok} provide output-based comparisons: like \ours, they transfer knowledge through generated examples, but prepare them at replacement rather than after each task.
Since neither method generates images, we provide 256 stored examples per inherited task to support multimodal transfer~\cite{rebuffi2017icarl,cho2026forget}.
Linear uses this buffer; Cross-LoRA and \ours retain no original task data.

\begin{figure*}[t]
  \centering
  \begingroup
  \captionsetup{font=small,skip=4pt}
  \captionsetup[subfigure]{font=scriptsize,skip=2pt,justification=centering,singlelinecheck=false,hypcap=true}
  \includegraphics[width=\textwidth]{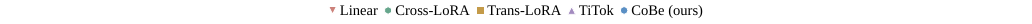}\par
  \vspace{0pt}\nointerlineskip
  \noindent%
  \begin{subfigure}[t]{\dimexpr\textwidth/3\relax}
    \includegraphics[width=\linewidth]{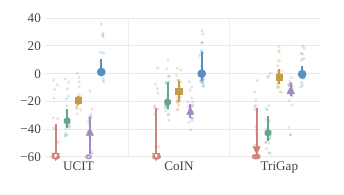}
    \caption{Knowledge preservation $P_s$}\label{fig:metrics-preservation}
  \end{subfigure}%
  \begin{subfigure}[t]{\dimexpr\textwidth/3\relax}
    \includegraphics[width=\linewidth]{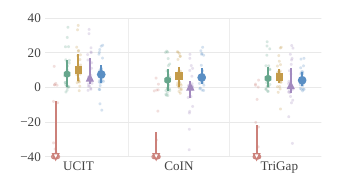}
    \caption{General gain $G_s$}\label{fig:metrics-gain}
  \end{subfigure}%
  \begin{subfigure}[t]{\dimexpr\textwidth/3\relax}
    \includegraphics[width=\linewidth]{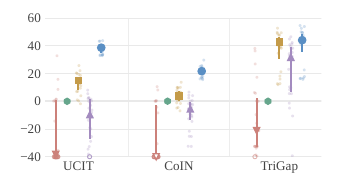}
    \caption{Non-triviality $N_s$}\label{fig:metrics-nontriviality}
  \end{subfigure}\par
  \caption{
  \textbf{Compatibility at replacement.}
  Markers: medians (hollow: off-axis);
  bars: interquartile ranges;
  dots: 24 settings per benchmark (8 model pairs $\times$ 3 CL methods).
  \textbf{(a)}~$P_s$: inherited tasks \vs old;
  \textbf{(b)}~$G_s$: mean on clean MMBench and MMStar \vs old;
  \textbf{(c)}~$N_s$: inherited tasks \vs new zero-shot.
  Compatibility requires $P_s \geq 0$, $G_s > 0$, and $N_s > 0$.
  See \cref{sec:supp:detailed-results} for an extended version of these results.
  }
  \label{fig:metrics}
  \endgroup
\end{figure*}

\myparagraph{Evaluation metrics.}
We report $P_s$, $G_s$, and $N_s$ (\cref{eq:metrics}) at replacement, as well as Acc~\cite{tang2026prism} (\cref{eq:avg}) and BWT~\cite{lopez2017gradient} (\cref{eq:bwt}) at stream end.
The held-out set $\mathcal{H}$ comprises MMBench~\cite{liu2024mmbench} and MMStar~\cite{chen2024we}; for each stream, we exclude questions from its constituent datasets (\cref{sec:supp:heldout}).

\subsection{Results}
\label{sec:experiments:results}

\myparagraph{Is the upgraded system better than the old one?}
\Cref{tab:swap-perpair} reports the last accuracy (Acc) of all 72 configurations.
\ours is the best transfer method in 68 of them, including all those with the SAME method, and
improves over
the old model in 61 configurations, against 21 for Trans-LoRA and 15 for TiTok, although both keep 256 stored examples per inherited task and \ours keeps none.
\ours stays ahead even at an equal data budget (\cref{sec:supp:ablations}).
The baselines fail in different ways.
Reusing the old adapters is fragile when the two models differ most: Linear collapses on Gemma 3 4B $\to$ Qwen3.5 9B (at most 23.1 in every setting), and Cross-LoRA trails \ours by 7 to 30 points on TriGap with CRAM and SAME.
Trans-LoRA and TiTok never collapse, but rarely recover the accuracy of the old model.
The few cases where \ours underperforms the old model occur mostly on TriGap (1--2 points) and on LLaVA-1.5 $\to$ InternVL (up to 5 points), where similar zero-shot performance leaves little room for gains to offset the transfer cost from the old model.

Compatibility at replacement also anticipates the final outcome: across all transfer methods, 48 of the 50 compatible replacements (blue cells) end at or above the old model, against 69 of the 310 incompatible ones.
Since it is assessed before learning subsequent tasks, compatibility offers an early and reliable signal of whether an upgrade will pay off.

\begin{figure*}[!t]
  \centering

  \begin{minipage}[t]{\dimexpr(\textwidth-\columnsep)/2\relax}
    \vspace{0pt}
    \centering
    \captionsetup{font=small,skip=4pt}

    \includegraphics[width=\linewidth]{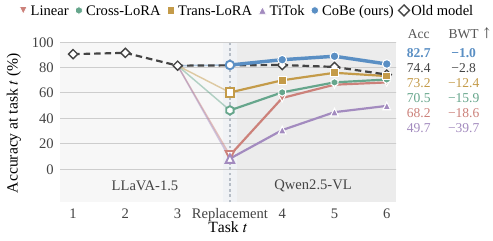}

    \caption{
    \textbf{Performance trajectory} (UCIT, SAME).
    Accuracy on tasks seen so far.
    Hollow markers denote replacement after task 3.
    Right: final Acc and BWT.}
    \label{fig:trajectory}
  \end{minipage}\hfill%
  \begin{minipage}[t]{\dimexpr(\textwidth-\columnsep)/2\relax}
    \vspace{0pt}
    \centering
    \captionsetup{font=small,skip=4pt}

    \includegraphics[width=\linewidth]{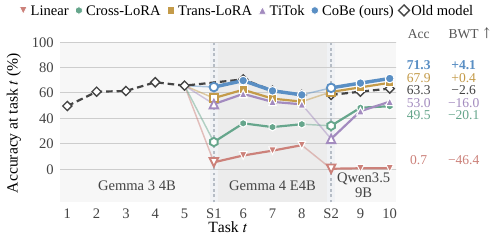}

    \caption{
    \textbf{Double replacement: cross-family chain} (TriGap, SAME).
    Accuracy on tasks seen so far.
    Hollow markers (S1, S2) denote replacements after tasks 5 and 8.
    Right: final Acc and BWT.
    }
    \label{fig:dswap}
  \end{minipage}
\end{figure*}

\myparagraph{Is the replacement compatible?}
\Cref{fig:metrics} shows the distribution of the three compatibility metrics at replacement over the 24 settings of each benchmark (8 model pairs and 3 CL methods), and the column ``Compatibility'' of \cref{tab:swap-perpair} counts the compatible ones.
\ours satisfies all three conditions in 38 of the 72 configurations (18 with FT-LoRA, 10 with CRAM, and 10 with SAME), against at most 10 for any baseline.
\emph{Knowledge preservation} (\cref{fig:metrics}a) most clearly distinguishes the methods: \ours keeps median $P_s$ within one point of zero across all benchmarks, while Cross-LoRA and TiTok incur median drops of up to 43 points, and even the strongest baseline, Trans-LoRA, drops by 3--20 points.
\emph{General gain} (\cref{fig:metrics}b) depends mostly on the new base model rather than on the transfer, as all methods but Linear have similar medians; it holds for \ours in 59 configurations.
Twelve of the 13 exceptions involve pairs where the new model's zero-shot advantage on $\mathcal{H}$ is at most 1.0 point. LLaVA-1.5 $\to$ InternVL-Chat is never compatible, as its zero-shot advantage is too small to offset transfer costs.
\emph{Non-triviality} (\cref{fig:metrics}c) holds for \ours in all 72 configurations, with median gains of 20 to 45 points over the new model zero-shot.

\myparagraph{Does the replacement pay off over the stream?}
\Cref{fig:trajectory} follows one configuration through the whole stream: LLaVA-1.5 $\to$ Qwen2.5-VL on UCIT with SAME, reporting after each task the last accuracy on the tasks seen so far.
The replacement after task 3 is where the methods diverge.
\ours keeps the accuracy of the old model, whereas all baselines drop sharply: Trans-LoRA to about 60, Cross-LoRA to about 46, and Linear and TiTok below 15.
On the later tasks, all methods improve, as they learn on a stronger base model, but none of the baselines recovers its loss at replacement: the best, Trans-LoRA, ends at 73.2, still below the old model (74.4).
\ours instead stays above the old model after every later task and ends 8.3 points higher (82.7).
BWT corroborates this pattern while also accounting for the loss at replacement: it is $-1.0$ for \ours, compared with $-12.4$ to $-39.7$ for the baselines, indicating that their forgetting stems primarily from the transfer itself rather than subsequent tasks.
Similar trends hold across many other configurations (\cref{sec:supp:trajectories}).

\myparagraph{Can the MLLM be replaced again?}
\Cref{fig:dswap} tracks Gemma 3 4B $\to$ Gemma 4 E4B $\to$ Qwen3.5 9B, replaced after TriGap tasks 5 and 8, with SAME.
Bequests are written once and passed on unchanged: Qwen3.5 9B trains on the first (tasks 1--5) and second (tasks 6--8) models' bequests without accessing either.
At the first replacement, \ours retains nearly all Gemma 3 4B accuracy while all baselines drop; on tasks 6--8, it tracks keeping Gemma 4 E4B (dashed line) down to about 58.
The second replacement lifts \ours to 64, ending at 71.3 ($\text{BWT} = +4.1$), ahead of Trans-LoRA (67.9) and keeping Gemma 4 E4B (63.3).
Later replacements require no changes to \ours: each new model trains on all accumulated bequests, as in the first replacement.

\subsection{Ablation Studies}
\label{sec:experiments:ablations}
All ablations use UCIT with LLaVA-1.5 $\to$ Qwen2.5-VL and FT-LoRA (\cref{tab:components-ucit,tab:bequest-ucit}).
Other results from the ablation study are in \cref{sec:supp:ablations}.

\begin{table}[t]
\begin{minipage}[t]{0.47\textwidth}
\centering
\caption{
    \textbf{What makes a bequest?}
    Component ablation on UCIT (LLaVA-1.5 $\to$ Qwen2.5-VL, FT-LoRA), replacing buffer components (\xmark) with bequest components (\cmark): retrieved images, generated question, and pseudo-label.
    We highlight \textbf{best} and \underline{second best}.
}
\label{tab:components-ucit}
\small
\setlength{\tabcolsep}{3pt}
\begin{tabular}{cccrrrr}
\toprule
Image & Ques. & Ans. & Acc\enspace$\uparrow$ & \multicolumn{1}{c}{$P_s\,\uparrow$} & \multicolumn{1}{c}{$G_s\,\uparrow$} & \multicolumn{1}{c}{$N_s\,\uparrow$} \\
\midrule
\multicolumn{3}{l}{\refLabel{Old, all tasks}} & \refVal{63.8} &  &  &  \\
\multicolumn{3}{l}{\refLabel{New, zero-shot}} & \refVal{51.7} &  &  &  \\
\midrule
\xmark & \xmark & \xmark & 76.4 & \deltaScore{}{+}{1.9} & \deltaScore{}{+}{23.3} & \deltaScore{}{+}{29.6} \\
\xmark & \cmark & \xmark & 73.8 & \deltaScore{}{$-$}{19.1} & \deltaScore{}{$-$}{24.1} & \deltaScore{}{+}{8.6} \\
\xmark & \xmark & \cmark & 73.9 & \deltaScore{}{+}{2.3} & \deltaScore{\underline}{+}{23.5} & \deltaScore{}{+}{29.9} \\
\xmark & \cmark & \cmark & 72.8 & \deltaScore{}{+}{1.7} & \deltaScore{}{+}{22.9} & \deltaScore{}{+}{29.4} \\
\cmark & \xmark & \xmark & 78.2 & \deltaScore{}{+}{6.1} & \deltaScore{\textbf}{+}{23.7} & \deltaScore{}{+}{33.7} \\
\cmark & \cmark & \xmark & 72.5 & \deltaScore{}{$-$}{15.8} & \deltaScore{}{$-$}{33.3} & \deltaScore{}{+}{11.9} \\
\cmark & \xmark & \cmark & \underline{78.3} & \deltaScore{\textbf}{+}{8.7} & \deltaScore{\underline}{+}{23.5} & \deltaScore{\textbf}{+}{36.4} \\
\cmark & \cmark & \cmark & \textbf{78.9} & \deltaScore{\underline}{+}{8.2} & \deltaScore{}{+}{20.2} & \deltaScore{\underline}{+}{35.9} \\
\bottomrule
\end{tabular}
\end{minipage}
\hfill
\begin{minipage}[t]{0.51\textwidth}
\centering
\caption{
    \textbf{When and how are bequests written?}
    UCIT ablation (LLaVA-1.5 $\to$ Qwen2.5-VL, FT-LoRA), \cmark\,\cmark: \ours.
    Questions: task-trained (\cmark) \vs zero-shot (\xmark).
    Answers: post-task $k$ (\cmark) \vs replacement $\phi_s^{\text{old}}$ (\xmark).
    We highlight \textbf{best} and \underline{second best}.
}
\label{tab:bequest-ucit}
\small
\setlength{\tabcolsep}{3pt}
\renewcommand{\arraystretch}{1.3}
\begin{tabular}{ccrrrr}
\toprule
\shortstack{Question\\writer\\$\Omega_k$} & \shortstack{Answer\\model\\$\phi_k^{\mathrm{old}}$} & Acc\enspace$\uparrow$ & \multicolumn{1}{c}{$P_s\,\uparrow$} & \multicolumn{1}{c}{$G_s\,\uparrow$} & \multicolumn{1}{c}{$N_s\,\uparrow$} \\
\midrule
\multicolumn{2}{l}{\refLabel{Old, all tasks}} & \refVal{63.8} &  &  &  \\
\multicolumn{2}{l}{\refLabel{New, zero-shot}} & \refVal{51.7} &  &  &  \\
\midrule
\xmark & \cmark & 71.5 & \deltaScore{}{$-$}{14.3} & \deltaScore{}{+}{13.0} & \deltaScore{}{+}{13.3} \\
\cmark & \xmark & \underline{74.9} & \deltaScore{\underline}{+}{5.0} & \deltaScore{\underline}{+}{18.6} & \deltaScore{\underline}{+}{32.7} \\
\cmark & \cmark & \textbf{78.9} & \deltaScore{\textbf}{+}{8.2} & \deltaScore{\textbf}{+}{20.2} & \deltaScore{\textbf}{+}{35.9} \\
\bottomrule
\end{tabular}
\end{minipage}

\end{table}

\myparagraph{What makes a bequest?}
\Cref{tab:components-ucit} starts from stored training examples and replaces their image, question, and answer with the bequest counterparts in every combination. All variants end well above both the old model (63.8) and the new model zero-shot (51.7), isolating each bequest component's contribution.
\emph{Retrieved images} improve over stored ones whenever questions and answers are consistent: preservation rises from
+1.7/+2.3 to +6.1/+8.7,
and last accuracy by up to 6.1 points.
\emph{Generated questions require generated answers.}
Paired with the original answers, they produce the only incompatible variants, violating preservation ($P_s = -19.1$ and $-15.8$) and collapsing general gain ($G_s = -24.1$ and $-33.3$): the generated question no longer matches the stored answer, so the new model learns to answer questions it was not asked, which also damages its general abilities.
Pseudo-labels avoid this mismatch, as they answer the question actually asked.
On stored image--question pairs, they instead cost 2.5 points of last accuracy \wrt the original answers, a small price for storing no answers.
\emph{The full bequest} achieves the highest last accuracy (78.9) and the second-best preservation and non-triviality ($+8.2$ and $+35.9$).
It is also the only variant that retains no original training data.

\myparagraph{When and how are bequests written?}
\Cref{tab:bequest-ucit} keeps the retrieved images and changes the model that writes the answers or the questions.
Writing the pseudo-labels at replacement with $\phi^{\text{old}}_s$, instead of after each task, lowers every metric: last accuracy by 4.0 points, preservation and non-triviality by 3.2, and general gain by 1.6.
By then, the old model has partly forgotten the earlier tasks, and its pseudo-labels pass this forgetting on to the new model; this is the setting of Trans-LoRA and TiTok, which generate their data only at replacement.
The replacement stays compatible here, but the loss grows with the forgetting of the CL method, which is largest for FT-LoRA.
Labeling after each task records each task at its best, and makes \ours independent of how the CL method handles forgetting.
Replacing the trained question generator with the old base model zero-shot costs more: last accuracy falls by 7.4 points, preservation is violated ($P_s = -14.3$), and general gain drops from $+20.2$ to $+13.0$.
Without training, the questions do not follow the format of the task, \eg, its answer options, so the pseudo-labels record a behavior different from the one learned on the task.

\section{Conclusion}
\label{sec:conclusion}

We introduced a new continual learning setting where the base model can change during the stream, and defined metrics to assess replacement compatibility in terms of knowledge preservation, general gain, and non-triviality.
We proposed \ours, which captures task behavior in bequests of retrieved images, generated questions, and model answers when each task is learned, before it can be forgotten.
\ours transfers acquired capabilities across MLLMs without task data or the old model, outperforming baselines across benchmarks, model pairs, and continual learning methods.
More broadly, bequests decouple a continual learner's accumulated knowledge from the model that acquired it,
motivating future work on
model-agnostic mechanisms that preserve general abilities while enabling seamless
model replacements.

\myparagraph{Acknowledgments.}
We acknowledge ISCRA for awarding this project access to the LEONARDO supercomputer, owned by the EuroHPC Joint Undertaking, hosted by CINECA (Italy).
This work was supported by the EU Horizon Europe projects ELIAS (No. 101120237) and ELLIOT (No. 101214398), and the FIS project GUIDANCE (No. FIS2023-03251).

\bibliographystyle{ieeenat_fullname}
\bibliography{main}

\beginappendix

\renewcommand{\floatpagefraction}{0.5}
\makeatletter
\setlength{\@fptop}{0pt}
\setlength{\@fpsep}{\floatsep}
\setlength{\@fpbot}{0pt plus 1fil}
\makeatother

This appendix provides additional technical and implementation details, alongside extended experimental results and further analyses that complement the main paper.
Specifically, the material is organized as follows:
\begin{itemize}
    \item \Cref{sec:supp:method} gives the pseudocode of \ours (\cref{sec:supp:algorithm}) and details how the bequests are built (\cref{sec:supp:bequests}).

    \item \Cref{sec:supp:benchmarks} describes the continual learning benchmarks and their metrics (\cref{sec:supp:cl-benchmarks}), and the held-out evaluation on MMBench and MMStar (\cref{sec:supp:heldout}).

    \item \Cref{sec:supp:implementation} provides the implementation details of \ours and of the baselines, together with all hyperparameters and their computational cost.

    \item \Cref{sec:supp:detailed-results} reports the results of all 72 configurations of \cref{tab:swap-perpair}.
    It also discusses the models without replacement (\cref{sec:supp:reference-model}). Finally, it extends the learning trajectory of \cref{fig:trajectory} to all model pairs and benchmarks, using SAME as the continual learning algorithm (\cref{sec:supp:trajectories}).

    \item \Cref{sec:supp:ablations} examines design choices such as the retrieval pool and the number of behavioral exemplars used at replacement, compares methods under a matched data budget (\cref{sec:supp:bequest-ablations}), and studies when and how bequests are written (\cref{sec:supp:writing-bequests}) and seed robustness (\cref{sec:supp:seeds}).

    \item \Cref{sec:supp:limitations} discusses the limitations of \ours.
\end{itemize}

\section{Method Details}
\label{sec:supp:method}

\subsection{Algorithm}
\label{sec:supp:algorithm}

\Cref{alg:cobe} summarizes \ours (\cref{sec:method}).
\textsc{PrepareBequest} builds a task bequest after each task, while its training set is still available.
The transfer procedure $\Pi$ runs when the new base model $\theta^{\text{new}}$ arrives after task $s$.
Bequests continue to be prepared beyond task $s$, enabling future base-model replacements (\cref{fig:dswap}).

\begin{algorithm*}[tp]
\caption{%
    \textbf{Continual learning with \ours.}
    \textsc{PrepareBequest} builds the task bequests, and $\Pi$ trains new adapters on the accumulated bequests at replacement.
}
\label{alg:cobe}
\small
\begin{algorithmic}[1]
\Require Task stream $\mathcal{T}_{1:T}$ with training sets $\mathcal{D}_t$,
         base models $\theta^{\text{old}}$ and $\theta^{\text{new}}$,
         continual learning method $\mathcal{C}$,
         replacement after task $s$
\Ensure Final adapted model
\Procedure{ContinualLearning}{$\mathcal{T}_{1:T},\theta^{\text{old}},\theta^{\text{new}},s$}
    \State $\theta \gets \theta^{\text{old}}$,\enspace $\Delta_0 \gets \varnothing$
    \For{$t=1,\ldots,T$}
        \State $\Delta_t \gets \mathcal{C}(\theta,\Delta_{t-1},\mathcal{D}_t)$,\enspace
            $\phi_t \gets (\theta,\Delta_t)$
            \Comment{\cref{eq:cl-loss}; $\theta=\theta^{\text{new}}$ once $t>s$}
        \State $\mathcal B_t \gets$
            \Call{PrepareBequest}{$\mathcal{D}_t,\phi_t$}
            \Comment{While $\mathcal{D}_t$ is available; also for $t>s$}
        \State Discard $\mathcal{D}_t$
        \If{$t=s$}
            \Comment{$\theta^{\text{new}}$ arrives: replace the base model}
            \State $\mathcal A_s \gets \bigcup_{j=1}^{s} \mathcal B_j$
            \State $\Delta_s^{\text{new}} \gets \Pi(\phi_s,\theta^{\text{new}};\mathcal A_s)$
                \Comment{\cref{eq:transfer}, with $\phi_s=\phi_s^{\text{old}}$ at this point}
            \State $\theta \gets \theta^{\text{new}}$,\enspace $\Delta_s \gets \Delta_s^{\text{new}}$
        \EndIf
    \EndFor
    \State \Return $(\theta,\Delta_T)$
\EndProcedure
\end{algorithmic}
\vspace{0.25\baselineskip}
\begin{algorithmic}[1]
\Require Fixed image pool $\mathcal{P}$, neighbor count $p$,
         candidate budget $b$, and question-generation prompt $c$
\Procedure{PrepareBequest}{$\mathcal{D}_k,\phi_k$}
    \Comment{\cref{sec:method:step-1}}
    \Statex \hspace{\algorithmicindent}\ding{182}~\textit{Visual retrieval}
    \State $\widetilde{\mathcal{V}}_k \gets$
        \Call{RetrieveImages}{$\mathcal{D}_k,\mathcal{P},p,b$}
        \Comment{Up to $p$ DINOv2 neighbors per training image, \cref{sec:supp:bequests}}

    \vspace{0.2\baselineskip}
    \Statex \hspace{\algorithmicindent}\ding{183}~\textit{Question generation}
    \State Fit $\Omega_k$ on the frozen base model $\theta$ of $\phi_k$
        \Comment{Learns to write the task question for an image, \cref{eq:question_objective}}
    \ForAll{$\tilde v_i \in \widetilde{\mathcal{V}}_k$}
        \State $\tilde q_i \gets$
            \Call{GenerateQuestion}{$(\theta,\Omega_k),\tilde v_i,c$}
    \EndFor
    \State Discard $\Omega_k$

    \vspace{0.2\baselineskip}
    \Statex \hspace{\algorithmicindent}\ding{184}~\textit{Pseudo-labeling}
    \ForAll{generated pairs $(\tilde v_i,\tilde q_i)$}
        \Comment{Label now: later models may have forgotten task $k$}
        \State $(\tilde y_i,\ell_i) \gets$
            \Call{GenerateAnswer}{$\phi_k,\tilde v_i,\tilde q_i$}
            \Comment{$\ell_i$: mean token log-probability of $\tilde y_i$}
    \EndFor

    \vspace{0.2\baselineskip}
    \Statex \hspace{\algorithmicindent}\textit{Filtering}
    \State Check answer validity and group valid answers by type
        \Comment{Apply the validity checks in \cref{sec:supp:bequests}}
    \State $\mathcal{B}_k \gets \varnothing$
    \ForAll{nonempty groups $G$ of valid answer indices}
        \Comment{Use separate thresholds for the two groups}
        \State $\tau_G \gets |G|^{-1}\sum_{i\in G}\ell_i$
        \State Add triplets in $G$ with $\ell_i \geq \tau_G$ to $\mathcal{B}_k$
    \EndFor
    \State \Return $\mathcal{B}_k$
        \Comment{\cref{eq:task_capsule}, $n_k=|\mathcal{B}_k|$}
\EndProcedure
\end{algorithmic}
\vspace{0.25\baselineskip}
\begin{algorithmic}[1]
\Require Continual learning method $\mathcal{C}$ and fixed budget $m$ of behavioral exemplars
\Procedure{$\Pi$}{$\phi^{\text{old}}_s,\theta^{\text{new}};\mathcal{A}_s$}
    \Comment{The pseudo-labels supply the targets, so $\Pi$ can run without $\phi^{\text{old}}_s$}
    \State $(\widehat{\mathcal{B}}_1,\ldots,\widehat{\mathcal{B}}_s) \gets$
        \Call{SelectBalanced}{$\mathcal{A}_s,m$}
        \Comment{Equal share per task, \cref{sec:supp:implementation}}
    \If{$\mathcal{C}$ is FT-LoRA}
        \State $\widehat{\mathcal{A}}_s \gets
            \bigcup_{k=1}^{s}\widehat{\mathcal{B}}_k$
        \State $\Delta_s^{\text{new}} \gets
            \mathcal{C}(\theta^{\text{new}},\varnothing,
                        \widehat{\mathcal{A}}_s)$
    \Else \Comment{SAME or CRAM}
        \State $\Delta_0^{\text{new}} \gets \varnothing$
        \For{$t=1,\ldots,s$}
            \State $\Delta_t^{\text{new}} \gets
                \mathcal{C}(\theta^{\text{new}},\Delta_{t-1}^{\text{new}},
                            \widehat{\mathcal{B}}_t)$
        \EndFor
    \EndIf
    \State \Return $\Delta_s^{\text{new}}$
\EndProcedure
\end{algorithmic}
\end{algorithm*}

\subsection{Bequest Construction}
\label{sec:supp:bequests}

\myparagraph{Retrieval and pseudo-labeling.}
The retrieval pool $\mathcal{P}$ combines CC12M~\cite{changpinyo2021conceptual}, CoSyn-400K~\cite{yang2025scaling}, and WIT~\cite{srinivasan2021wit}, indexed using DINOv2-L~\cite{oquab2023dinov2}.
We retrieve up to three nearest neighbors per training image and remove repeated images and near-duplicates.
We treat a candidate as a near-duplicate if its cosine similarity to any training image of the task exceeds 0.96.
We retain at most 8,000 candidate images per task, using the selection procedure in \cref{sec:method:step-1}.

Each question generator $\Omega_k$ uses the frozen vision encoder, fine-tunes the multimodal projector as in~\cite{guo2025mcitlib}, and applies LoRA to every linear layer of the decoder blocks of the pre-trained base model.
The generator is trained on 4,000 image--question pairs from $\mathcal{D}_k$ and is discarded after the questions are generated.
The adapted model $\phi_k$ generates the pseudo-labels after task $k$. We filter them by validity and confidence before using the retained triplets as behavioral exemplars (\cref{sec:method:step-1}).
Since $\Omega_k$ is independent of $\Delta_k$, it can be trained alongside the continual learning method on $\mathcal{D}_k$.
\Cref{tab:hyperparameters} summarizes the main settings.

\myparagraph{Answer validity.}
Validity checks assess whether a pseudo-label $\tilde{y}$ follows the required answer format, using the generated question $\tilde{q}$ and, for fixed-vocabulary tasks, the training answers in $\mathcal{D}_k$.
A question is considered multiple-choice if it lists at least two options labeled by consecutive letters or numbers at the start of a line; the answer must identify one of the listed options.
To detect fixed-vocabulary tasks, \ie, tasks whose answers come from a closed set of labels such as the class names of ImageNet-R, we shuffle the answers in $\mathcal{D}_k$ and split them into two halves.
If fewer than 1\% of the distinct answers in the second half are absent from the first, generated answers must belong to the vocabulary of $\mathcal{D}_k$.
For all other questions, answers are accepted unless empty or truncated at the generation limit.

\myparagraph{Tasks with a fixed question.}
Some tasks ask the same question for every image, \eg, ImageNet-R and VizWiz-Caption in UCIT.
In these cases, the question generator $\Omega_k$ learns to reproduce the fixed question (\cref{sec:method:step-1}).

\section{Benchmarks and Evaluation Protocol}
\label{sec:supp:benchmarks}

\subsection{Continual Learning Benchmarks}
\label{sec:supp:cl-benchmarks}

\begin{figure*}[p]
\centering
\includegraphics[width=\textwidth]{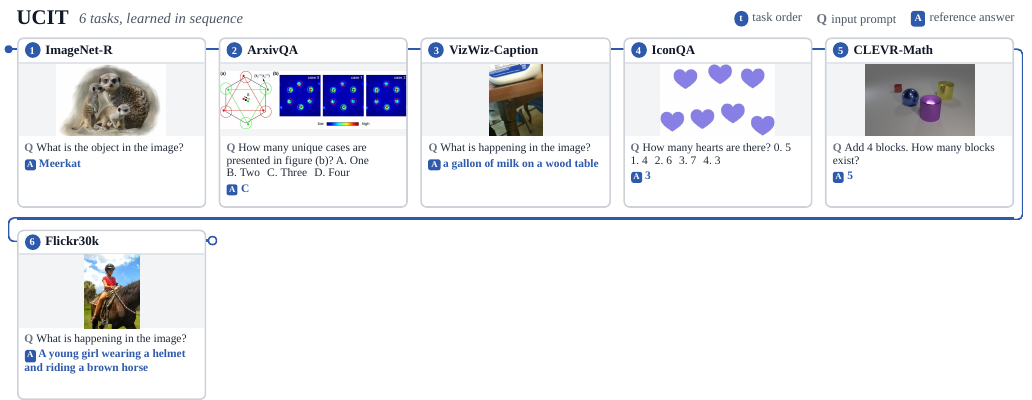}\par\vspace{6bp}
\includegraphics[width=\textwidth]{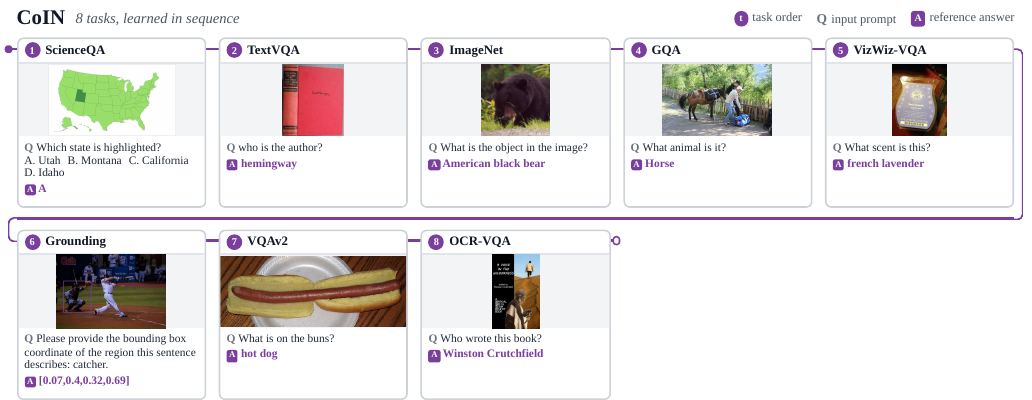}\par\vspace{6bp}
\includegraphics[width=\textwidth]{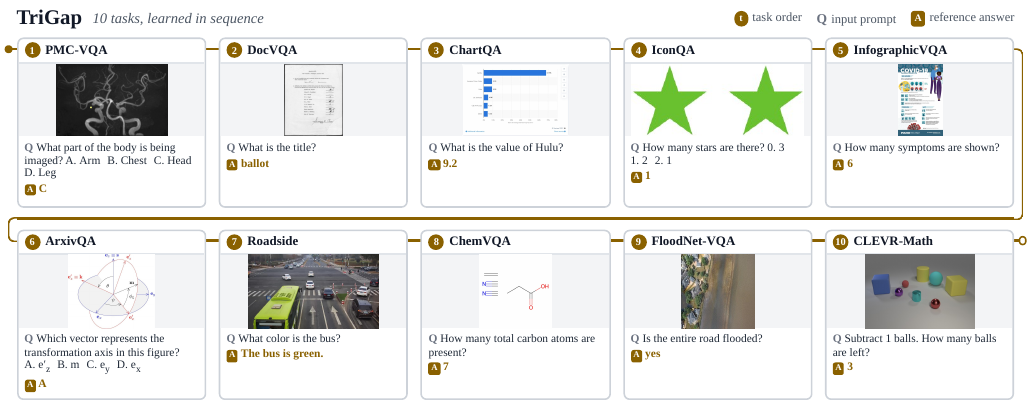}
\caption{
    \textbf{Continual learning task streams.}
    From top to bottom: UCIT~\cite{guo2025hide}, CoIN~\cite{chen2024coin}, and TriGap~\cite{tang2026prism,xie2026same}, with one example per task.
    Tasks are reported in learning order, with the input image ($v_i$), prompt ($q_i$), and the ground-truth answer ($y_i$).
}
\label{fig:bench}
\end{figure*}

\myparagraph{Data.}
We use the public annotations for UCIT and the \texttt{CoIN\_sample} subset of CoIN~\cite{chen2024coin} released by HiDe-LLaVA~\cite{guo2025hide} (Hugging Face \texttt{HaiyangGuo/UCIT}, revision \texttt{c28c148}), and TriGap released by SAME~\cite{xie2026same} (\texttt{JuntaoTang/TriGap}, revision \texttt{49cb511}).
Our experimental setup follows PRISM~\cite{tang2026prism}.
As in \cref{sec:experiments:setup}, replacement occurs halfway through each stream ($s=T/2$) in the single-replacement experiments.
Every model and continual learning method learns each task in a single pass over its training set $\mathcal{D}_t$ and is evaluated on its designated evaluation split $\mathcal{D}^{\text{test}}_t$.
\Cref{tab:bench-ucit,tab:bench-coin,tab:bench-trigap} give the dataset sizes, and \cref{fig:bench} shows one example per task. Both follow the learning order.
For CoIN's GQA, Grounding, VQAv2, and OCR-VQA tasks, the table distinguishes training examples from question--answer pairs because each example contains multiple pairs.
Dataset counts reflect the publicly released annotation files.
All compared methods use the same released files, ensuring consistent data across comparisons.

\myparagraph{Metrics.}
Unless stated otherwise, each task uses exact-match accuracy.
Captioning tasks use the mean of BLEU-1--4, METEOR, ROUGE-L, and CIDEr.
DocVQA and InfographicVQA use average normalized Levenshtein similarity (ANLS) without a cutoff. TextVQA uses standard VQA accuracy over its 10 human answers, and Grounding counts a prediction as correct if its intersection over union (IoU) with the ground truth exceeds 0.5.

\begin{table*}[t]
\centering
\captionsetup[subtable]{font=footnotesize,skip=2pt}
\caption{
    \textbf{Benchmark details.}
    Summary details of the three benchmarks used in our experiments.
    Left to right: (a) UCIT, (b) CoIN, and (c) TriGap.
    QA: question--answer pairs, for CoIN tasks with multiple pairs per training example.
}
\label{tab:bench-cl}
\scriptsize
\setlength{\tabcolsep}{3pt}
\begin{subtable}[t]{0.29\textwidth}
\centering
\caption{UCIT~\cite{guo2025hide}}
\label{tab:bench-ucit}
\begin{tabular}{lrr}
\toprule
Dataset & Train & Eval. \\
\midrule
ImageNet-R~\cite{hendrycks2021many} & 23,998 & 3,000 \\
ArxivQA~\cite{li2024multimodal} & 40,000 & 3,000 \\
VizWiz-Caption~\cite{gurari2020captioning} & 40,000 & 3,000 \\
IconQA~\cite{lu2021iconqa} & 29,859 & 3,000 \\
CLEVR-Math~\cite{lindstrom2022clevr} & 40,000 & 3,000 \\
Flickr30k~\cite{plummer2015flickr30k} & 40,000 & 3,000 \\
\bottomrule
\end{tabular}
\end{subtable}\hfill
\begin{subtable}[t]{0.37\textwidth}
\centering
\caption{CoIN~\cite{chen2024coin}}
\label{tab:bench-coin}
\begin{tabular}{lrrr}
\toprule
Dataset & Train & QA & Eval. \\
\midrule
ScienceQA~\cite{lu2022learn} & 12,726 & -- & 4,241 \\
TextVQA~\cite{singh2019towards} & 34,602 & -- & 5,000 \\
ImageNet~\cite{deng2009imagenet} & 20,000 & -- & 3,000 \\
GQA~\cite{hudson2019gqa} & 20,000 & 262,492 & 3,000 \\
VizWiz~\cite{gurari2018vizwiz} & 20,523 & -- & 4,319 \\
Grounding~\cite{kazemzadeh2014referitgame,yu2016modeling,mao2016generation} & 20,000 & 115,024 & 3,000 \\
VQAv2~\cite{goyal2017making} & 20,000 & 107,599 & 3,000 \\
OCR-VQA~\cite{mishra2019ocr} & 20,000 & 96,509 & 3,000 \\
\bottomrule
\end{tabular}
\end{subtable}\hfill
\begin{subtable}[t]{0.30\textwidth}
\centering
\caption{TriGap~\cite{tang2026prism,xie2026same}}
\label{tab:bench-trigap}
\begin{tabular}{lrr}
\toprule
Dataset & Train & Eval. \\
\midrule
PMC-VQA~\cite{zhang2023pmc} & 40,000 & 3,000 \\
DocVQA~\cite{mathew2021docvqa} & 30,000 & 5,349 \\
ChartQA~\cite{masry2022chartqa} & 25,000 & 2,500 \\
IconQA~\cite{lu2021iconqa} & 10,000 & 3,000 \\
InfographicVQA~\cite{mathew2022infographicvqa} & 20,000 & 2,801 \\
ArxivQA~\cite{li2024multimodal} & 10,000 & 3,000 \\
Roadside~\cite{guan2026roadscenevqa} & 30,023 & 3,000 \\
ChemVQA~\cite{bhuma2025chemvqa} & 15,392 & 3,000 \\
FloodNet-VQA~\cite{rahnemoonfar2021floodnet,sarkar2023sam} & 5,898 & 1,833 \\
CLEVR-Math~\cite{lindstrom2022clevr} & 10,000 & 3,000 \\
\bottomrule
\end{tabular}
\end{subtable}

\vspace{1em}

\caption{
    \textbf{Held-out benchmark details.}
    Summary details of the two held-out benchmarks used in our experiments.
    Left to right: (a) MMBench and (b) MMStar.
    Qs: total number of questions; UCIT, CoIN, and TriGap: number of questions retained for each stream after removing those whose source dataset is used in the stream (\cref{sec:supp:heldout}).
}
\label{tab:bench-heldout}
\begin{subtable}[t]{0.48\textwidth}
\centering
\caption{MMBench~\cite{liu2024mmbench}, v1.0 English dev split}
\label{tab:bench-mmbench}
\begin{tabular*}{\linewidth}{@{\extracolsep{\fill}}lrrrr}
\toprule
Category & Qs & UCIT & CoIN & TriGap \\
\midrule
Coarse perception & 296 & 296 & 281 & 296 \\
Fine-grained (single instance) & 293 & 283 & 247 & 283 \\
Fine-grained (cross instance) & 143 & 143 & 129 & 143 \\
Attribute reasoning & 199 & 199 & 133 & 199 \\
Relation reasoning & 115 & 115 & 88 & 115 \\
Logic reasoning & 118 & 118 & 86 & 118 \\
\midrule
Total & 1,164 & 1,154 & 964 & 1,154 \\
\bottomrule
\end{tabular*}
\end{subtable}\hfill
\begin{subtable}[t]{0.48\textwidth}
\centering
\caption{MMStar~\cite{chen2024we}}
\label{tab:bench-mmstar}
\begin{tabular*}{\linewidth}{@{\extracolsep{\fill}}lrrrr}
\toprule
Category & Qs & UCIT & CoIN & TriGap \\
\midrule
Coarse perception & 250 & 250 & 242 & 250 \\
Fine-grained perception & 250 & 249 & 245 & 247 \\
Instance reasoning & 250 & 248 & 208 & 248 \\
Logical reasoning & 250 & 216 & 227 & 206 \\
Science \& technology & 250 & 250 & 218 & 250 \\
Mathematics & 250 & 226 & 244 & 213 \\
\midrule
Total & 1,500 & 1,439 & 1,384 & 1,414 \\
\bottomrule
\end{tabular*}
\end{subtable}
\end{table*}

\subsection{Held-out Evaluation}
\label{sec:supp:heldout}

\myparagraph{Data.}
The held-out suite $\mathcal{H}$ comprises MMBench~\cite{liu2024mmbench} and MMStar~\cite{chen2024we}, two multiple-choice benchmarks of general multimodal abilities.
We use the 1,164 questions of the English dev split of MMBench v1.0 (Hugging Face \texttt{HuggingFaceM4/MMBench}, revision \texttt{215b79e}) and the 1,500 questions of MMStar.

\myparagraph{Overlap with the streams.}
To measure general abilities beyond the task stream, we filter $\mathcal{H}$ separately for UCIT, CoIN, and TriGap, excluding questions identified as coming from datasets in that stream, \eg, ScienceQA in CoIN and IconQA in UCIT and TriGap.
\Cref{tab:bench-mmbench,tab:bench-mmstar} report the number of questions retained for each stream. All transfer methods and reference models on a given stream use the same subsets.
We count CLEVR and its variants as one dataset, and for CoIN we also remove questions on COCO images, which several of its tasks use.

\myparagraph{Prompting and decoding.}
The prompt contains the question, its lettered options, and the instruction ``Answer with the option's letter from the given choices directly.''
MMBench questions can come with a context passage (\eg, the description of an experiment), which precedes the question.
We apply greedy decoding, generating at most 128 new tokens.

\myparagraph{Metrics.}
We report the accuracy over the retained questions of each benchmark, and $M_{\mathcal{H}}$ is their mean.
MMBench uses CircularEval~\cite{liu2024mmbench}: a question counts as correct only if it is answered correctly under every shifted order of its options.

\section{Implementation Details}
\label{sec:supp:implementation}

\myparagraph{Training at replacement.}
At replacement, we train new adapters on the frozen new base model using the hyperparameters of the continual learning method and a fixed budget of behavioral exemplars, split equally among the inherited tasks.
If a bequest is too small to fill its share, we redistribute the unused slots to other tasks, each of which contributes more exemplars from its own bequest.
FT-LoRA~\cite{tang2026prism} learns all bequests as a single task, with their examples shuffled together, whereas SAME~\cite{xie2026same} and CRAM~\cite{tang2026cram} learn them as $s$ sequential tasks (\cref{sec:method:step-2}).
\Cref{tab:hyperparameters} summarizes the main settings.
For Gemma 4 12B, we lower the learning rate to $10^{-4}$ in all its runs, including without replacement, since $2\times10^{-4}$ is unstable on this model.

\begin{table}[t]
\begin{minipage}[t]{0.53\textwidth}
\centering
\caption{
    \textbf{Hyperparameters} shared by all model pairs, benchmarks, and continual learning methods, unless stated otherwise.
}
\label{tab:hyperparameters}
\footnotesize
\setlength{\tabcolsep}{3pt}
\begin{tabular}{ll}
\toprule
\multicolumn{2}{l}{\textit{Bequest preparation}} \\
Retrieval pool $\mathcal{P}$ & CC12M, CoSyn-400K, WIT \\
Visual encoder & DINOv2-L, cosine similarity \\
Neighbors per image $p$ & 3 \\
Near-duplicate threshold & 0.96 \\
Candidates per task $b$ & 8,000 \\
\midrule
\multicolumn{2}{l}{\textit{Question generator $\Omega_k$}} \\
Vision encoder & frozen \\
Multimodal projector & fine-tuned, learning rate $2\times10^{-5}$ \\
LoRA modules & all linear layers of the decoder blocks \\
LoRA rank, $\alpha$, dropout & 16, 32, 0.05 \\
Training pairs per task & 4,000 \\
Gradient clipping & 1.0 (none for LLaVA-1.5) \\
\midrule
\multicolumn{2}{l}{\textit{Optimization ($\Omega_k$, CL, and replacement)}} \\
Optimizer & AdamW, $\beta = (0.9, 0.999)$, $\epsilon = 10^{-8}$ \\
Weight decay & 0 \\
Learning rate & $2\times10^{-4}$ \\
Schedule & cosine decay after 3\% warm-up \\
Seed & 42 \\
\midrule
\multicolumn{2}{l}{\textit{Transfer}} \\
Effective bequest size & 3.2--3.5k \\
Buffer size (baselines) & 256 per inherited task \\
\bottomrule
\end{tabular}
\end{minipage}
\hfill
\begin{minipage}[t]{0.44\textwidth}
\centering
\caption{
    \textbf{Computational cost.}
    A100-equivalent GPU-hours per inherited task, averaged over the 72 configurations: producing the transfer data (Data) and adapting the new model to it (Adaptation).
    Compatible: configurations compatible at replacement, out of 72.
}
\label{tab:cost}
\footnotesize
\setlength{\tabcolsep}{2.5pt}
\begin{tabular}{lcccc}
\toprule
 & \multicolumn{3}{c}{A100-hours per task\enspace$\downarrow$} & \\
\cmidrule(lr){2-4}
Method & Data & Adaptation & Total & Compatible\enspace$\uparrow$ \\
\midrule
\refLabel{New, all tasks} & \refVal{--} & \refVal{4.0} & \refVal{4.0} & \\
\midrule
Linear     & $<$0.1 & 0.1 & 0.1 & 0 \\
Cross-LoRA & --     & 0.1 & 0.1 & 2 \\
Trans-LoRA & 0.8    & 0.8 & 1.6 & 10 \\
TiTok      & 0.2    & 1.5 & 1.7 & 0 \\
\ours      & 1.1    & 0.6 & 1.7 & \textbf{38} \\
\bottomrule
\end{tabular}
\end{minipage}

\end{table}

\myparagraph{Distillation-based baselines.}
Since Trans-LoRA~\cite{wang2024translora} and TiTok~\cite{jung2026titok} generate only text, we extend them to \emph{multimodal continual learning} tasks using a buffer of 256 stored examples per inherited task~\cite{rebuffi2017icarl,cho2026forget}, whose images serve as visual inputs for the generated data.
Trans-LoRA generates questions with the new base model and keeps those that a discriminator, trained on the real questions of the task, cannot distinguish from real ones.
TiTok generates questions with the old adapted model and weights the tokens on which the old adapters change the prediction of the old base model.
Both answer the generated questions with $\phi^{\text{old}}_s$ at replacement, and train the new model on 125 generated examples per task.

\myparagraph{Mapping-based baselines.}
Linear and Cross-LoRA test whether the old adapters can be reused directly on the new model.
Linear is a baseline we construct, inspired by CAST~\cite{kari2025activation} and hidden-state alignment~\cite{chen2026transferring}.
Following~\cite{chen2026transferring}, it fits linear maps that align the hidden states of the new model with those of the old adapted model, using the same buffer of 256 stored examples per inherited task.
The maps remain frozen during the later tasks.
Cross-LoRA~\cite{xia2025cross} instead maps the old adapter weights without task data.
It aligns the singular vectors of the two models' base weights, obtained via truncated SVD, using least-squares mappings.
These mappings are then applied to the original low-rank updates to adapt them to the weight dimensions of the new base model.
Cross-LoRA was originally designed for text-only LLMs and exhibits limited transfer of the original low-rank updates in our multimodal setting.
For LLaVA-1.5 $\to$ Qwen2.5-VL, the mapped updates retain only approximately 6\% of the original norm.
At replacement, non-triviality $N_s$ ranges from $-0.7$ to $+0.3$ points across the 72 configurations (\crefrange{tab:supp-metrics-ucit-ftlora}{tab:supp-metrics-trigap-same}).

\myparagraph{Computational cost.}
We report A100-equivalent GPU-hours, \ie, wall-clock time $\times$ allocated GPUs, converted across the NVIDIA A100 64 GB, NVIDIA H100 64 GB, and AMD MI250X GPUs we used.
\Cref{tab:cost} reports the cost per inherited task, averaged over the 72 configurations of \cref{tab:swap-perpair}.
\ours costs 1.7 A100-hours per task, comparable to Trans-LoRA and TiTok (1.6 and 1.7), but only 0.6 of them are spent at replacement: the bequests are built during the stream, right after each task, whereas Trans-LoRA and TiTok produce their data at replacement.
Embedding the image pool costs 5.8 A100-hours once and is accounted for separately from the per-task cost.
The mapping-based baselines cost about 0.1 A100-hours per inherited task but achieve at most 2 compatible replacements out of 72, compared with 38 for \ours.
Training the new model on the original data of each task (\emph{New, all tasks}) costs 4.0 A100-hours per task.
Therefore, compute is not the limiting factor: each bequest is built once and can be reused at later replacements.

\section{Detailed Results}
\label{sec:supp:detailed-results}

\begin{table*}[t]
\centering
\caption{
    \textbf{Reference models.}
    Each model alone, \ie, with no replacement: zero-shot, and after continual learning on all the tasks of each benchmark with each method (Acc).
}
\label{tab:refs}
\small
\setlength{\tabcolsep}{2.8pt}
\begin{tabular}{l@{\hspace{12pt}}ccc@{\hspace{12pt}}ccc@{\hspace{12pt}}ccc@{\hspace{12pt}}ccc}
\toprule
 & \multicolumn{3}{@{}c@{\hspace{12pt}}}{Zero-shot} & \multicolumn{3}{@{}c@{\hspace{12pt}}}{FT-LoRA} & \multicolumn{3}{@{}c@{\hspace{12pt}}}{CRAM} & \multicolumn{3}{@{}c}{SAME} \\
\cmidrule(l{.5em}r{\dimexpr 9pt+.5em\relax}){2-4} \cmidrule(l{.5em}r{\dimexpr 9pt+.5em\relax}){5-7} \cmidrule(l{.5em}r{\dimexpr 9pt+.5em\relax}){8-10} \cmidrule(l{.5em}r{\dimexpr 0pt+.5em\relax}){11-13}
Model & UCIT & CoIN & TriGap & UCIT & CoIN & TriGap & UCIT & CoIN & TriGap & UCIT & CoIN & TriGap \\
\midrule
Qwen2.5-VL 7B & 51.7 & 51.7 & 47.0 & 77.5 & 66.5 & 71.6 & 84.5 & 74.1 & 73.2 & 83.5 & 77.4 & 73.7 \\
Qwen3-VL 2B & 39.7 & 51.7 & 33.9 & 74.5 & 69.1 & 66.4 & 84.6 & 71.1 & 69.7 & 82.7 & 77.0 & 69.5 \\
Qwen3-VL 8B & 53.7 & 55.8 & 43.9 & 69.4 & 71.1 & 71.3 & 85.6 & 75.2 & 73.8 & 83.4 & 80.4 & 74.0 \\
Qwen3.5 9B & 45.3 & 56.2 & 41.8 & 69.1 & 70.6 & 66.9 & 86.2 & 76.7 & 75.8 & 84.4 & 81.5 & 75.7 \\
Gemma 3 4B & 27.2 & 37.4 & 20.4 & 61.8 & 49.5 & 57.5 & 79.9 & 56.0 & 63.0 & 77.6 & 70.1 & 61.2 \\
Gemma 4 E4B & 29.1 & 41.8 & 24.4 & 63.5 & 49.6 & 62.1 & 81.1 & 65.7 & 68.8 & 79.7 & 75.0 & 68.2 \\
Gemma 4 12B & 38.9 & 40.9 & 29.1 & 57.6 & 40.0 & 62.4 & 82.7 & 68.7 & 69.6 & 59.5 & 74.5 & 51.0 \\
LLaVA-1.5 7B & 32.0 & 56.1 & 21.7 & 63.8 & 60.3 & 42.8 & 75.5 & 65.3 & 48.3 & 74.4 & 69.9 & 49.1 \\
InternVL-Chat 7B & 36.2 & 56.4 & 23.4 & 66.7 & 61.7 & 41.9 & 78.8 & 66.4 & 48.4 & 76.1 & 70.4 & 48.1 \\
\bottomrule
\end{tabular}
\end{table*}

\myparagraph{Per-configuration results.}
\Cref{tab:supp-metrics-ucit-ftlora,tab:supp-metrics-ucit-cram,tab:supp-metrics-ucit-same,tab:supp-metrics-coin-ftlora,tab:supp-metrics-coin-cram,tab:supp-metrics-coin-same,tab:supp-metrics-trigap-ftlora,tab:supp-metrics-trigap-cram,tab:supp-metrics-trigap-same} report the 72 configurations of \cref{tab:swap-perpair}, with one table per benchmark and continual learning method.
Besides the five transfer methods, each panel reports four references: the old and new base models zero-shot ($\phi^{\text{old}}_0$ and $\phi^{\text{new}}_0$), the old model trained on the whole stream without replacement ($\phi^{\text{old}}_T$), and the new model trained on the original data of every task with the same continual learning method (\emph{New, all tasks}).
At stream end, we report: last accuracy on the inherited tasks $\mathcal{T}_{1:s}$ (Old), on the later tasks $\mathcal{T}_{s+1:T}$ (New), and on all tasks (Acc, \cref{eq:avg}), together with the backward transfer (BWT, \cref{eq:bwt}).
At replacement, we report knowledge preservation $P_s$, general gain $G_s$, and non-triviality $N_s$ (\cref{eq:metrics}).
We report MMBench and MMStar accuracy and their mean $M_{\mathcal{H}}$ at both points.

\subsection{Reference Models}
\label{sec:supp:reference-model}

\myparagraph{Does zero-shot accuracy predict the benefit of an upgrade?}
\Cref{tab:refs} reports each model on its own, zero-shot and after continual learning on all tasks of each benchmark.
A higher zero-shot accuracy does not imply a higher accuracy after continual learning: on UCIT, Qwen3-VL 8B is ahead of Qwen2.5-VL 7B zero-shot (53.7 \vs 51.7) but behind it after FT-LoRA (69.4 \vs 77.5).
The benefit of an upgrade thus cannot be read from zero-shot accuracy alone, which motivates measuring compatibility after the transfer (\cref{eq:compat}).

\myparagraph{How close is \ours to the new model trained on all tasks?}
\Crefrange{tab:supp-metrics-ucit-ftlora}{tab:supp-metrics-trigap-same} compare \ours with \emph{New, all tasks}, which learns every task on $\theta^{\text{new}}$ from its original data.
With \ours, the new model learns the inherited tasks from bequests. Its median difference in Acc relative to \emph{New, all tasks} is $-0.8$ points, and it matches or exceeds that reference in 23 of the 72 configurations.
The gap lies on the inherited tasks (median $-1.9$), whereas on the later tasks, which both learn from the same data, the median difference is $0.0$.

\subsection{Learning Trajectories}
\label{sec:supp:trajectories}

\myparagraph{Computing the trajectories.}
\Cref{fig:trajectories-same-ucit,fig:trajectories-same-coin,fig:trajectories-same-trigap} extend \cref{fig:trajectory} to all eight model pairs and three benchmarks, with SAME.
After each task, each curve reports the average accuracy of the deployed model on the tasks seen so far, so that its last point is Acc (\cref{eq:avg}).
At task $s$, we evaluate the old adapted model after it learns $\mathcal{T}_s$ and the new model immediately after replacement, shown by the hollow markers.
The dashed line is the old model trained on the whole stream without replacement.

\myparagraph{Does the replacement pay off for every model pair?}
\Cref{fig:trajectories-same-ucit,fig:trajectories-same-coin,fig:trajectories-same-trigap} show that the transfer methods often diverge at replacement, as in \cref{fig:trajectory}.
\ours ends with the highest Acc among transfer methods in all 24 settings, and above the old model in 20.
It ends below the old model with LLaVA-1.5 $\to$ InternVL-Chat on CoIN and TriGap (by 2.2 and 4.9 points), whose new model adds little (\cref{tab:refs}), and with Qwen2.5-VL $\to$ Qwen3-VL 8B and Gemma 4 E4B $\to$ Gemma 4 12B on TriGap (by 1.0 and 2.0).
\ours also forgets the least (highest BWT) among transfer methods in all 24 settings, with a median BWT of $-1.4$ points compared with $-9.1$ for Trans-LoRA, the strongest baseline.

\section{Additional Ablations}
\label{sec:supp:ablations}

\renewcommand{\topfraction}{0.85}
\renewcommand{\textfraction}{0.1}

\subsection{Bequest Ablations}
\label{sec:supp:bequest-ablations}

\Cref{tab:ablation-ucit,tab:ablation-coin-single-column,tab:ablation-trigap-single-column} report additional transfer ablations for LLaVA-1.5 $\to$ Qwen2.5-VL with SAME on each benchmark.
By default, the retrieval pool combines CC12M, CoSyn-400K, and WIT. At replacement, the new base model trains on the accumulated bequests, with an average budget per inherited task of 3,477 behavioral exemplars on UCIT, 3,472 on CoIN, and 3,196 on TriGap (\cref{sec:supp:implementation}).
\suppressfloats[t]

\begin{table}[t]
\begin{minipage}[t]{0.48\textwidth}
  \centering
  \caption{
    \textbf{Ablations on UCIT} (SAME), with LLaVA-1.5 $\to$ Qwen2.5-VL.
    \emph{Retrieval Pool}: bequests built from each pool separately.
    \emph{Visual Retrieval}: bequests built from random images instead of retrieved ones, with trained or zero-shot (ZS) question generation.
    \emph{Replay Buffer}: using stored examples, or mixing them with bequests.
    \emph{Bequest Size}: number of examples per bequest.
    \emph{Confidence Filter}: disabling confidence filtering.
    \emph{Baselines}: the other transfer methods, alone and trained on bequests (+ bequests).
  }
  \label{tab:ablation-ucit}
  \begingroup
  \footnotesize
  \setlength{\tabcolsep}{2.25pt}
  \setlength{\heavyrulewidth}{0.6pt}
  \setlength{\lightrulewidth}{0.25pt}
  \setlength{\cmidrulewidth}{0.25pt}
  \begin{tabular*}{\columnwidth}{@{\extracolsep{\fill}\hspace{\tabcolsep}}lrrrrr}
    \toprule
    Variant & Acc\enspace$\uparrow$ & \multicolumn{1}{c}{$M_{\mathcal{H}}\,\uparrow$} & \multicolumn{1}{c}{$P_s\,\uparrow$} & \multicolumn{1}{c}{$G_s\,\uparrow$} & \multicolumn{1}{c}{$N_s\,\uparrow$} \\
    \midrule
    \refVal{\emph{Old, all tasks}} & \refVal{74.4} & \refVal{48.6} & & &  \\
    \refVal{\emph{New, zero-shot}} & \refVal{51.7} & \refVal{72.0} & & &  \\
    \addlinespace[3pt]
    \textbf{Default (\ours)} & 82.7 & 72.4 & $+0.5$ & $+23.8$ & $+35.6$ \\
    \midrule
    \multicolumn{6}{c}{\textit{Retrieval Pool}} \\
    \cmidrule(lr){1-6}
    CC12M only & 82.8 & 70.5 & $+0.1$ & $+21.9$ & $+35.2$ \\
    CoSyn-400K only & 77.7 & 69.0 & $-9.6$ & $+20.4$ & $+25.5$ \\
    WIT only & 82.0 & 71.7 & $+0.4$ & $+23.1$ & $+35.4$ \\
    \midrule
    \multicolumn{6}{c}{\textit{Visual Retrieval}} \\
    \cmidrule(lr){1-6}
    random & 78.2 & 69.9 & $-7.8$ & $+21.3$ & $+27.3$ \\
    random, ZS quest. & 71.2 & 70.0 & $-30.7$ & $+21.4$ & $+4.3$ \\
    \midrule
    \multicolumn{6}{c}{\textit{Replay Buffer}} \\
    \cmidrule(lr){1-6}
    256 samples & 79.5 & 72.2 & $-8.6$ & $+23.6$ & $+26.5$ \\
    3,477 samples & 82.5 & 72.8 & $+1.0$ & $+24.2$ & $+36.1$ \\
    Buffer + bequests (1:3) & 82.8 & 72.3 & $-0.6$ & $+23.7$ & $+34.5$ \\
    \midrule
    \multicolumn{6}{c}{\textit{Bequest Size}} \\
    \cmidrule(lr){1-6}
    256 & 79.4 & 73.0 & $-7.8$ & $+24.4$ & $+27.2$ \\
    1,000 & 82.6 & 72.8 & $-0.9$ & $+24.1$ & $+34.2$ \\
    $\approx$10k & 82.5 & 68.5 & $+1.1$ & $+19.9$ & $+36.2$ \\
    \midrule
    \multicolumn{6}{c}{\textit{Confidence Filter}} \\
    \cmidrule(lr){1-6}
    \ding{55} Disabled & 81.7 & 71.7 & $-1.6$ & $+23.1$ & $+33.5$ \\
    \midrule
    \multicolumn{6}{c}{\textit{Baselines}} \\
    \cmidrule(lr){1-6}
    Linear & 68.2 & 16.6 & $-70.5$ & $-32.0$ & $-35.5$ \\
    \plusBequests & 71.3 & 14.5 & $-77.1$ & $-34.1$ & $-42.0$ \\
    \addlinespace[1pt]
    Cross-LoRA & 70.5 & 72.1 & $-35.2$ & $+23.5$ & $-0.1$ \\
    \plusBequests & 82.9 & 72.6 & $+0.4$ & $+24.0$ & $+35.5$ \\
    \addlinespace[1pt]
    Trans-LoRA & 73.2 & 71.8 & $-21.1$ & $+23.2$ & $+14.0$ \\
    \plusBequests & 82.6 & 72.1 & $+0.6$ & $+23.5$ & $+35.7$ \\
    \addlinespace[1pt]
    TiTok & 49.7 & 71.4 & $-73.2$ & $+22.8$ & $-38.1$ \\
    \plusBequests & 74.3 & 71.7 & $-21.5$ & $+23.1$ & $+13.6$ \\
    \bottomrule
  \end{tabular*}
  \endgroup
\end{minipage}
\hfill
\begin{minipage}[t]{0.48\textwidth}
  \centering
  \caption{
    \textbf{Ablations on CoIN} (SAME), with LLaVA-1.5 $\to$ Qwen2.5-VL.
    \emph{Retrieval Pool}: bequests built from each pool separately.
    \emph{Visual Retrieval}: bequests built from random images instead of retrieved ones, with trained or zero-shot (ZS) question generation.
    \emph{Replay Buffer}: using stored examples, or mixing them with bequests.
    \emph{Bequest Size}: number of examples per bequest.
    \emph{Confidence Filter}: disabling confidence filtering.
    \emph{Baselines}: the other transfer methods, alone and trained on bequests (+ bequests).
  }
  \label{tab:ablation-coin-single-column}
  \begingroup
  \footnotesize
  \setlength{\tabcolsep}{2.25pt}
  \setlength{\heavyrulewidth}{0.6pt}
  \setlength{\lightrulewidth}{0.25pt}
  \setlength{\cmidrulewidth}{0.25pt}
  \begin{tabular*}{\columnwidth}{@{\extracolsep{\fill}\hspace{\tabcolsep}}lrrrrr}
    \toprule
    Variant & Acc\enspace$\uparrow$ & \multicolumn{1}{c}{$M_{\mathcal{H}}\,\uparrow$} & \multicolumn{1}{c}{$P_s\,\uparrow$} & \multicolumn{1}{c}{$G_s\,\uparrow$} & \multicolumn{1}{c}{$N_s\,\uparrow$} \\
    \midrule
    \refVal{\emph{Old, all tasks}} & \refVal{69.9} & \refVal{51.8} &  & &  \\
    \refVal{\emph{New, zero-shot}} & \refVal{51.7} & \refVal{72.0} &  & &  \\
    \addlinespace[3pt]
    \textbf{Default (\ours)} & 75.9 & 71.3 & $+5.3$ & $+19.5$ & $+25.7$ \\
    \midrule
    \multicolumn{6}{c}{\textit{Retrieval Pool}} \\
    \cmidrule(lr){1-6}
    CC12M only & 75.1 & 72.1 & $+5.2$ & $+20.3$ & $+25.6$ \\
    CoSyn-400K only & 61.2 & 69.5 & $-22.6$ & $+17.6$ & $-2.1$ \\
    WIT only & 74.3 & 71.6 & $+5.0$ & $+19.8$ & $+25.4$ \\
    \midrule
    \multicolumn{6}{c}{\textit{Visual Retrieval}} \\
    \cmidrule(lr){1-6}
    random & 72.4 & 72.2 & $-0.7$ & $+20.4$ & $+19.7$ \\
    random, ZS quest. & 64.6 & 70.2 & $-18.7$ & $+18.4$ & $+1.7$ \\
    \midrule
    \multicolumn{6}{c}{\textit{Replay Buffer}} \\
    \cmidrule(lr){1-6}
    256 samples & 75.0 & 72.3 & $+2.8$ & $+20.5$ & $+23.3$ \\
    3,472 samples & 76.5 & 72.9 & $+7.5$ & $+21.1$ & $+28.0$ \\
    Buffer + bequests (1:3) & 75.6 & 72.3 & $+6.1$ & $+20.5$ & $+26.5$ \\
    \midrule
    \multicolumn{6}{c}{\textit{Bequest Size}} \\
    \cmidrule(lr){1-6}
    256 & 71.7 & 71.0 & $+1.0$ & $+19.1$ & $+21.5$ \\
    1,000 & 70.4 & 70.9 & $+4.3$ & $+19.1$ & $+24.7$ \\
    $\approx$9.3k & 75.7 & 70.6 & $+5.4$ & $+18.8$ & $+25.8$ \\
    \midrule
    \multicolumn{6}{c}{\textit{Confidence Filter}} \\
    \cmidrule(lr){1-6}
    \ding{55} Disabled & 75.6 & 70.4 & $+5.1$ & $+18.5$ & $+25.5$ \\
    \midrule
    \multicolumn{6}{c}{\textit{Baselines}} \\
    \cmidrule(lr){1-6}
    Linear & 64.8 & 7.1 & $-76.6$ & $-44.7$ & $-56.2$ \\
    \plusBequests & 66.3 & 14.7 & $-60.5$ & $-37.1$ & $-40.1$ \\
    \addlinespace[1pt]
    Cross-LoRA & 63.6 & 72.0 & $-20.4$ & $+20.2$ & $+0.1$ \\
    \plusBequests & 74.5 & 70.7 & $+5.4$ & $+18.9$ & $+25.8$ \\
    \addlinespace[1pt]
    Trans-LoRA & 68.9 & 72.2 & $-10.5$ & $+20.3$ & $+10.0$ \\
    \plusBequests & 73.6 & 71.0 & $+4.9$ & $+19.2$ & $+25.3$ \\
    \addlinespace[1pt]
    TiTok & 55.7 & 70.9 & $-35.0$ & $+19.1$ & $-14.5$ \\
    \plusBequests & 69.8 & 70.8 & $-13.2$ & $+19.0$ & $+7.2$ \\
    \bottomrule
  \end{tabular*}
  \endgroup
\end{minipage}

\end{table}

\begin{table}[t]
\begin{minipage}[t]{0.48\textwidth}
  \centering
  \caption{
    \textbf{Ablations on TriGap} (SAME), with LLaVA-1.5 $\to$ Qwen2.5-VL.
    \emph{Retrieval Pool}: bequests built from each pool separately.
    \emph{Visual Retrieval}: bequests built from random images instead of retrieved ones, with trained or zero-shot (ZS) question generation.
    \emph{Replay Buffer}: using stored examples, or mixing them with bequests.
    \emph{Bequest Size}: number of examples per bequest.
    \emph{Confidence Filter}: disabling confidence filtering.
    \emph{Baselines}: the other transfer methods, alone and trained on bequests (+ bequests).
  }
  \label{tab:ablation-trigap-single-column}
  \begingroup
  \footnotesize
  \setlength{\tabcolsep}{2.25pt}
  \setlength{\heavyrulewidth}{0.6pt}
  \setlength{\lightrulewidth}{0.25pt}
  \setlength{\cmidrulewidth}{0.25pt}
  \begin{tabular*}{\columnwidth}{@{\extracolsep{\fill}\hspace{\tabcolsep}}lrrrrr}
    \toprule
    Variant & Acc\enspace$\uparrow$ & \multicolumn{1}{c}{$M_{\mathcal{H}}\,\uparrow$} & \multicolumn{1}{c}{$P_s\,\uparrow$} & \multicolumn{1}{c}{$G_s\,\uparrow$} & \multicolumn{1}{c}{$N_s\,\uparrow$} \\
    \midrule
    \refVal{\emph{Old, all tasks}} & \refVal{49.1} & \refVal{49.6} &  & &  \\
    \refVal{\emph{New, zero-shot}} & \refVal{47.0} & \refVal{71.8} &  & &  \\
    \addlinespace[3pt]
    \textbf{Default (\ours)} & 69.0 & 51.1 & $+19.8$ & $+1.5$ & $+22.6$ \\
    \midrule
    \multicolumn{6}{c}{\textit{Retrieval Pool}} \\
    \cmidrule(lr){1-6}
    CC12M only & 70.8 & 59.7 & $+30.2$ & $+10.1$ & $+32.9$ \\
    CoSyn-400K only & 69.9 & 63.1 & $+12.3$ & $+13.5$ & $+15.0$ \\
    WIT only & 70.7 & 63.1 & $+29.1$ & $+13.5$ & $+31.8$ \\
    \midrule
    \multicolumn{6}{c}{\textit{Visual Retrieval}} \\
    \cmidrule(lr){1-6}
    random & 72.5 & 67.0 & $+33.1$ & $+17.5$ & $+35.8$ \\
    random, ZS quest. & 69.6 & 71.8 & $+28.1$ & $+22.2$ & $+30.8$ \\
    \midrule
    \multicolumn{6}{c}{\textit{Replay Buffer}} \\
    \cmidrule(lr){1-6}
    256 samples & 72.2 & 72.1 & $+34.8$ & $+22.5$ & $+37.5$ \\
    3,196 samples & 73.1 & 71.9 & $+37.0$ & $+22.3$ & $+39.8$ \\
    Buffer + bequests (1:3) & 71.3 & 66.9 & $+34.1$ & $+17.3$ & $+36.8$ \\
    \midrule
    \multicolumn{6}{c}{\textit{Bequest Size}} \\
    \cmidrule(lr){1-6}
    256 & 70.5 & 68.6 & $+25.1$ & $+19.1$ & $+27.8$ \\
    1,000 & 69.8 & 66.4 & $+22.2$ & $+16.8$ & $+24.9$ \\
    $\approx$5.9k & 70.0 & 55.6 & $+19.4$ & $+6.0$ & $+22.1$ \\
    \midrule
    \multicolumn{6}{c}{\textit{Confidence Filter}} \\
    \cmidrule(lr){1-6}
    \ding{55} Disabled & 69.7 & 65.4 & $+16.7$ & $+15.9$ & $+19.4$ \\
    \midrule
    \multicolumn{6}{c}{\textit{Baselines}} \\
    \cmidrule(lr){1-6}
    Linear & 47.5 & 0.2 & $-43.7$ & $-49.4$ & $-41.0$ \\
    \plusBequests & 63.3 & 14.5 & $-38.9$ & $-35.0$ & $-36.2$ \\
    \addlinespace[1pt]
    Cross-LoRA & 54.6 & 71.8 & $-2.8$ & $+22.2$ & $-0.1$ \\
    \plusBequests & 68.7 & 55.5 & $+22.7$ & $+5.9$ & $+25.4$ \\
    \addlinespace[1pt]
    Trans-LoRA & 67.6 & 62.7 & $+15.4$ & $+13.1$ & $+18.1$ \\
    \plusBequests & 68.8 & 55.3 & $+19.6$ & $+5.7$ & $+22.4$ \\
    \addlinespace[1pt]
    TiTok & 55.3 & 65.4 & $-7.7$ & $+15.8$ & $-4.9$ \\
    \plusBequests & 54.2 & 52.1 & $-17.1$ & $+2.5$ & $-14.4$ \\
    \bottomrule
  \end{tabular*}
  \endgroup
\end{minipage}
\hfill
\begin{minipage}[t]{0.48\textwidth}
\centering
\caption{
    \textbf{Equal data budget} (SAME), with LLaVA-1.5 $\to$ Qwen2.5-VL.
    Last accuracy with a budget of 256 examples per inherited task. The budget counts stored training examples supplied to Linear, Trans-LoRA, and TiTok, and behavioral exemplars supplied to \ours.
    We highlight \textbf{best} and \underline{second best}.
}
\label{tab:budget}
\footnotesize
\setlength{\tabcolsep}{1.8pt}
\begin{tabular}{lccccc}
\toprule
 & \multicolumn{2}{c}{Examples per task} & \multicolumn{3}{c}{Acc\enspace$\uparrow$} \\
\cmidrule(lr){2-3}\cmidrule(l){4-6}
Method & Stored & Bequest & UCIT & CoIN & TriGap \\
\midrule
\refLabel{Old, all tasks}  & & & \refVal{74.4} & \refVal{69.9} & \refVal{49.1} \\
\refLabel{New, zero-shot}  & & & \refVal{51.7} & \refVal{51.7} & \refVal{47.0} \\
\midrule
Linear     & 256 & 0   & 68.2 & 64.8 & 47.5 \\
Trans-LoRA & 256 & 0   & \underline{73.2} & \underline{68.9} & \underline{67.6} \\
TiTok      & 256 & 0   & 49.7 & 55.7 & 55.3 \\
\ours      & 0   & 256 & \textbf{79.4} & \textbf{71.7} & \textbf{70.5} \\
\midrule
\refLabel{\ours, full bequests} & \refVal{0} & \refVal{3.2--3.5k} & \refVal{82.7} & \refVal{75.9} & \refVal{69.0} \\
\bottomrule
\end{tabular}
\end{minipage}

\end{table}

\myparagraph{Does the retrieval pool matter?}
The \emph{Retrieval Pool} rows of \cref{tab:ablation-ucit,tab:ablation-coin-single-column,tab:ablation-trigap-single-column} build the bequests from each pool alone.
On UCIT and CoIN, using either CC12M or WIT alone changes Acc by at most 1.6 points relative to using the combined pool.
Using CoSyn-400K alone lowers Acc by 5.0 and 14.7 points and violates knowledge preservation ($P_s = -9.6$ and $-22.6$).
On TriGap, whose tasks include documents, charts, and infographics, every single pool is ahead of the union (69.9--70.8 \vs 69.0 Acc).
For the three configurations tested here, the combined pool yields compatible replacements without selecting a pool for each task domain.
Pool size and image domain both vary in this comparison.

\myparagraph{Is visual retrieval necessary?}
The \emph{Visual Retrieval} rows replace the retrieved images with random images from the same pool under the same transfer budget.
On UCIT and CoIN, random images violate preservation ($P_s = -7.8$ and $-0.7$, against $+0.5$ and $+5.3$) and lower Acc by 4.5 and 3.5 points.
Writing the questions zero-shot as well, without $\Omega_k$ (\emph{random, ZS quest.}), reduces the transfer to pseudo-rehearsal~\cite{robins1995catastrophic} and lowers Acc by 11.5 and 11.3 points ($P_s = -30.7$ and $-18.7$).
On TriGap, random images are instead ahead of retrieved ones (72.5 \vs 69.0 Acc).
Here, retrieval draws 85\% of the ChartQA images from CoSyn-400K.
We hypothesize that inaccurate pseudo-labels on retrieved charts can impair the stronger reading abilities of Qwen2.5-VL. Random images may still help the new model learn the task format.
Among the single-pool variants on TriGap, CoSyn-400K yields the lowest $P_s$.

\begin{table*}[t]
  \centering
  \caption{
    \textbf{Seed robustness} of \ours (LLaVA-1.5 $\to$ Qwen2.5-VL).
    Mean over three seeds, with the standard deviation as subscript.
    Old and New break down the last accuracy (Acc) on the inherited and later tasks, respectively.
  }
  \label{tab:seeds}
  \begingroup
  \small
  \setlength{\tabcolsep}{3.5pt}
  \setlength{\heavyrulewidth}{0.6pt}
  \setlength{\lightrulewidth}{0.25pt}
  \setlength{\cmidrulewidth}{0.25pt}
    \begin{tabular}{llcccccc}
      \toprule
      CL method & Benchmark & Old & New & Acc & $P_s$ & $G_s$ & $N_s$ \\
      \midrule
      \multirow{3}{*}{FT-LoRA} & UCIT & $71.0_{\pm 0.5}$ & $86.3_{\pm 0.0}$ & $78.6_{\pm 0.2}$ & $+8.7_{\pm 0.3}$ & $+20.8_{\pm 1.1}$ & $+36.4_{\pm 0.3}$ \\
       & CoIN & $69.4_{\pm 2.3}$ & $69.8_{\pm 0.3}$ & $69.6_{\pm 1.2}$ & $+22.7_{\pm 0.2}$ & $+17.9_{\pm 0.7}$ & $+25.2_{\pm 0.2}$ \\
       & TriGap & $78.4_{\pm 0.6}$ & $61.7_{\pm 0.3}$ & $70.1_{\pm 0.3}$ & $+18.5_{\pm 0.4}$ & $+9.8_{\pm 1.5}$ & $+18.1_{\pm 0.4}$ \\
      \midrule
      \multirow{3}{*}{CRAM} & UCIT & $82.8_{\pm 0.2}$ & $86.0_{\pm 0.1}$ & $84.4_{\pm 0.1}$ & $+2.0_{\pm 0.2}$ & $+20.9_{\pm 1.3}$ & $+36.5_{\pm 0.2}$ \\
       & CoIN & $76.5_{\pm 0.3}$ & $64.2_{\pm 1.1}$ & $70.4_{\pm 0.5}$ & $+2.4_{\pm 1.2}$ & $+18.5_{\pm 0.4}$ & $+21.9_{\pm 1.2}$ \\
       & TriGap & $56.6_{\pm 0.1}$ & $64.6_{\pm 0.1}$ & $60.6_{\pm 0.0}$ & $+14.2_{\pm 0.4}$ & $+13.0_{\pm 0.5}$ & $+15.9_{\pm 0.4}$ \\
      \midrule
      \multirow{3}{*}{SAME} & UCIT & $79.9_{\pm 0.1}$ & $85.6_{\pm 0.0}$ & $82.8_{\pm 0.1}$ & $+0.5_{\pm 0.2}$ & $+22.6_{\pm 0.9}$ & $+35.5_{\pm 0.2}$ \\
       & CoIN & $81.2_{\pm 0.1}$ & $68.4_{\pm 2.1}$ & $74.8_{\pm 1.1}$ & $+5.2_{\pm 0.1}$ & $+19.4_{\pm 0.1}$ & $+25.6_{\pm 0.1}$ \\
       & TriGap & $75.2_{\pm 1.1}$ & $64.7_{\pm 0.5}$ & $70.0_{\pm 0.7}$ & $+21.1_{\pm 1.0}$ & $+7.0_{\pm 3.9}$ & $+23.8_{\pm 1.0}$ \\
      \bottomrule
    \end{tabular}
  \endgroup
\end{table*}

\begin{table}[t]
\begin{minipage}[t]{0.455\textwidth}
\centering
\caption{
    \textbf{When and how are bequests written?}
    Ablation on three benchmarks (LLaVA-1.5 $\to$ Qwen2.5-VL, FT-LoRA), \cmark\,\cmark: \ours.
    Questions: task-trained (\cmark) \vs zero-shot (\xmark).
    Answers: post-task $k$ (\cmark) \vs replacement $\phi_s^{\text{old}}$ (\xmark).
    We highlight \textbf{best} and \underline{second best}.
}
\label{tab:bequest-all}
\footnotesize
\setlength{\tabcolsep}{2pt}
\begin{tabular}{ccrrrr}
\toprule
\shortstack{Question\\writer $\Omega_k$} & \shortstack{Answer model\\$\phi_k^{\mathrm{old}}$} & Acc\enspace$\uparrow$ & \multicolumn{1}{c}{$P_s\,\uparrow$} & \multicolumn{1}{c}{$G_s\,\uparrow$} & \multicolumn{1}{c}{$N_s\,\uparrow$} \\
\midrule
\multicolumn{6}{c}{\textit{UCIT}} \\
\cmidrule(lr){1-6}
\xmark & \cmark & 71.5 & \deltaScore{}{$-$}{14.3} & \deltaScore{}{+}{13.0} & \deltaScore{}{+}{13.3} \\
\cmark & \xmark & \underline{74.9} & \deltaScore{\underline}{+}{5.0} & \deltaScore{\underline}{+}{18.6} & \deltaScore{\underline}{+}{32.7} \\
\cmark & \cmark & \textbf{78.9} & \deltaScore{\textbf}{+}{8.2} & \deltaScore{\textbf}{+}{20.2} & \deltaScore{\textbf}{+}{35.9} \\
\midrule
\multicolumn{6}{c}{\textit{CoIN}} \\
\cmidrule(lr){1-6}
\xmark & \cmark & 63.4 & \deltaScore{}{$-$}{10.9} & \deltaScore{}{+}{14.7} & \deltaScore{}{$-$}{8.5} \\
\cmark & \xmark & \underline{64.8} & \deltaScore{\underline}{+}{3.1} & \deltaScore{\underline}{+}{16.3} & \deltaScore{\underline}{+}{5.6} \\
\cmark & \cmark & \textbf{71.1} & \deltaScore{\textbf}{+}{22.4} & \deltaScore{\textbf}{+}{18.5} & \deltaScore{\textbf}{+}{24.9} \\
\midrule
\multicolumn{6}{c}{\textit{TriGap}} \\
\cmidrule(lr){1-6}
\xmark & \cmark & \underline{69.3} & \deltaScore{\underline}{+}{16.6} & \deltaScore{\textbf}{+}{16.4} & \deltaScore{\underline}{+}{16.2} \\
\cmark & \xmark & \underline{69.3} & \deltaScore{}{+}{12.0} & \deltaScore{}{+}{7.9} & \deltaScore{}{+}{11.6} \\
\cmark & \cmark & \textbf{69.7} & \deltaScore{\textbf}{+}{18.2} & \deltaScore{\underline}{+}{8.4} & \deltaScore{\textbf}{+}{17.8} \\
\bottomrule
\end{tabular}
\end{minipage}
\hfill
\begin{minipage}[t]{0.53\textwidth}
\centering
\caption{
    \textbf{Who writes the answers?}
    UCIT ablation (LLaVA-1.5 $\to$ Qwen2.5-VL, SAME) at replacement, on the inherited tasks.
    All rows share the images and questions of \ours and change only the model that writes the pseudo-labels; those of the base models are not filtered.
    $\phi_k^{\text{old}}$: \ours.
    We highlight \textbf{best} and \underline{second best}.
}
\label{tab:answer-source-ucit}
\footnotesize
\setlength{\tabcolsep}{2pt}
\begin{tabular*}{\linewidth}{@{\extracolsep{\fill}\hspace{\tabcolsep}}crrrr@{\hspace{3\tabcolsep}}rr}
\toprule
\shortstack{Answer\\model} & ImageNet-R & ArxivQA & VizWiz & Mean$\,\uparrow$ & \multicolumn{1}{c}{$P_s\,\uparrow$} & \multicolumn{1}{c}{$N_s\,\uparrow$} \\
\midrule
\multicolumn{4}{l}{\refLabel{Old at replacement}} & \refVal{81.4} & & \\
\multicolumn{4}{l}{\refLabel{New, zero-shot}} & \refVal{46.3} & & \\
\midrule
$\theta^{\text{old}}$ & 18.1 & 66.1 & \underline{42.5} & 42.3 & $-39.1$ & $-4.0$ \\
$\theta^{\text{new}}$ & \underline{28.9} & \underline{94.4} & 17.8 & \underline{47.0} & \underline{$-34.4$} & \underline{$+0.7$} \\
$\phi_k^{\text{old}}$ & \textbf{85.9} & \textbf{95.8} & \textbf{63.9} & \textbf{81.9} & $\mathbf{+0.5}$ & $\mathbf{+35.6}$ \\
\bottomrule
\end{tabular*}
\end{minipage}

\end{table}

\myparagraph{Can bequests replace stored examples?}
The \emph{Replay Buffer} rows train the new model on 256 stored training examples per inherited task, on a buffer matching the default budget of \ours (\emph{3,477 samples} on UCIT), or on stored examples and behavioral exemplars mixed in a 1:3 ratio.
On UCIT and CoIN, bequests are ahead of 256 stored examples ($+3.2$ and $+0.9$ Acc), which violate preservation on UCIT ($P_s = -8.6$), and are within 0.6 points of as many stored examples; mixing the two changes Acc by at most 0.3 points.
On TriGap, stored examples are ahead at both sizes (72.2 and 73.1 \vs 69.0 Acc), and mixing them with bequests raises Acc by 2.3 points.
In these configurations, bequests match or improve on the smaller buffer on UCIT and CoIN. The advantage of stored examples on TriGap is consistent with the hypothesis that the quality of the pseudo-labels matters for document and chart tasks.

\myparagraph{How many behavioral exemplars are needed at replacement?}
The \emph{Bequest Size} rows vary the average number of behavioral exemplars used per inherited task at replacement.
Increasing the budget to about 1.9--2.9$\times$ the default changes Acc by at most 1.0 point.
Budgets of 256 or 1,000 exemplars per task lower Acc by up to 3.3 points on UCIT and 5.5 on CoIN. On TriGap, Acc stays within 1.5 points of the default.

\myparagraph{Is the confidence filter needed?}
The \emph{Confidence Filter} row keeps the overall transfer budget and selects behavioral exemplars from all valid pseudo-labels before confidence filtering (\cref{sec:method:step-1}).
Without the filter, the replacement violates preservation on UCIT ($P_s = -1.6$ \vs $+0.5$) and loses 1.0 point of Acc.
On TriGap, $P_s$ falls from $+19.8$ to $+16.7$, while Acc stays within the variation across seeds (69.7 \vs 69.0, \cref{tab:seeds}).
On CoIN, removing the filter changes Acc by 0.3 points and $P_s$ by 0.2 points.
With the filter, the UCIT replacement meets the knowledge preservation condition and $P_s$ is higher on TriGap.

\myparagraph{Is the advantage of \ours due to more data?}
\Cref{tab:budget} compares transfer methods at a budget of 256 examples per inherited task. This budget counts stored training examples supplied to Linear, Trans-LoRA, and TiTok, and behavioral exemplars supplied to \ours (\cref{sec:supp:implementation}).
Even at this budget, \ours is the best method on all three benchmarks, ahead of Trans-LoRA, the strongest baseline, by 6.2, 2.8, and 2.9 points of Acc on UCIT, CoIN, and TriGap.
It also ends above the old model on every benchmark, whereas Trans-LoRA does so only on TriGap.
Increasing the budget from 256 exemplars to the default raises Acc by 3.3 points on UCIT and 4.2 on CoIN, and lowers it by 1.5 on TriGap. At the matched budget, \ours leads on all three benchmarks.

\myparagraph{Do bequests help the baselines?}
The \emph{Baselines} rows of \cref{tab:ablation-ucit,tab:ablation-coin-single-column,tab:ablation-trigap-single-column} combine each transfer baseline with our bequests (\emph{+ bequests}), replacing the data the baseline would otherwise use.
Linear fits its maps on the bequests instead of stored training examples.
Cross-LoRA still maps the old adapters to the new model without data.
We then fine-tune the mapped adapters on the bequests, with the same training as \ours.
Trans-LoRA and TiTok train on the bequests instead of their own generated examples and keep only their selection mechanism: Trans-LoRA's discriminator discards the questions it judges unrealistic, and TiTok keeps the examples and tokens on which the adapted old model departs most from its base model.
Bequests raise Cross-LoRA and Trans-LoRA to within 2.3 points of \ours in Acc on all three benchmarks, \eg, from 70.5 and 73.2 to 82.9 and 82.6 on UCIT.
TiTok improves on UCIT and CoIN ($+24.6$ and $+14.1$ Acc) but not on TriGap, and remains 6.1 to 14.8 points below \ours.
Linear still collapses on the held-out suite ($M_{\mathcal{H}} \le 14.7$ at replacement).
Since these rows use the same bequests as \ours and differ only in the mechanism of each baseline, their gap to \ours isolates what that mechanism adds.
Cross-LoRA and Trans-LoRA approach \ours in Acc when given its bequests. Linear and TiTok still trail \ours on all three benchmarks.

\subsection{When and How Bequests Are Written}
\label{sec:supp:writing-bequests}

\Cref{tab:bequest-all} extends the ablation in \cref{tab:bequest-ucit} from UCIT to CoIN and TriGap. One variant replaces the trained question generator with the old base model zero-shot. The other generates pseudo-labels at replacement with $\phi^{\text{old}}_s$.
On CoIN, both changes lower Acc by more than 6 points.
Zero-shot questions make the replacement incompatible ($P_s = -10.9$, $N_s = -8.5$), and answers written at replacement lower $P_s$ from $+22.4$ to $+3.1$: by then, the old model no longer answers ImageNet in the label vocabulary of the task, and none of its answers matches a training label.
On TriGap, all variants end within 0.4 points of Acc, but writing the answers at replacement lowers $P_s$ from $+18.2$ to $+12.0$.
On all three benchmarks, \ours has the highest Acc and $P_s$.

\Cref{tab:answer-source-ucit} keeps the images and questions of the UCIT bequests and writes the pseudo-labels with either the old ($\theta^{\text{old}}$) or the new ($\theta^{\text{new}}$) base model zero-shot instead of $\phi^{\text{old}}_k$.
Both variants violate preservation ($P_s = -39.1$ and $-34.4$).
With the pseudo-labels of $\theta^{\text{old}}$, the new model falls below its zero-shot accuracy on the inherited tasks ($N_s = -4.0$); with those of $\theta^{\text{new}}$, it gains only 0.7 points.
The gap to \ours is largest on ImageNet-R and VizWiz, whereas on ArxivQA the pseudo-labels of $\theta^{\text{new}}$ are within 1.4 points (94.4 \vs 95.8).
In this configuration, images and questions alone transfer little: the inherited tasks are carried by the pseudo-labels written after each task.

\subsection{Seed Robustness}
\label{sec:supp:seeds}

\Cref{tab:seeds} reports means and standard deviations over three seeds per benchmark and CL method for LLaVA-1.5 $\to$ Qwen2.5-VL with \ours. The seed varies only for training the new model.
The standard deviation of Acc is at most 1.2 points, and every run is compatible at replacement.
The most variable metric is $G_s$ on TriGap with SAME ($\pm 3.9$).

\section{Limitations}
\label{sec:supp:limitations}
We introduced continual learning across base model replacements and proposed \ours, which transfers acquired capabilities through task bequests.
While effective, \ours can be improved in several directions.
First, bequests record the answers of the old model, so if the old model answers incorrectly, the new model learns its errors.
\ours limits this effect by writing the answers right after each task and filtering them by validity and confidence, but cannot verify that they are correct.
Second, \ours relies on an external image pool, so transfer depends on how well the pool covers the domain of each task.
Combining natural, synthetic, and encyclopedic images works across our benchmarks without any knowledge of future tasks, but specialized domains may require a dedicated pool.
Finally, \ours is designed for settings in which the original task data cannot be retained.
When they can, training the new model directly on them remains a valid alternative, which \ours approaches without storing any task data (median gap of 0.8 points of Acc, \cref{sec:supp:reference-model}).

\clearpage
\begingroup
\captionsetup[subfigure]{font=small,labelfont=normalfont,justification=centering,singlelinecheck=false,skip=2pt,hypcap=true}
\renewcommand{\thesubfigure}{\alph{subfigure}}
\captionsetup[subfigure]{labelformat=parens}

\begin{figure*}[p]
  \centering
  \begin{minipage}[t][0.77\textheight][s]{\textwidth}
  \begin{subfigure}[t]{0.48\textwidth}
    \centering
    \includegraphics[width=\linewidth]{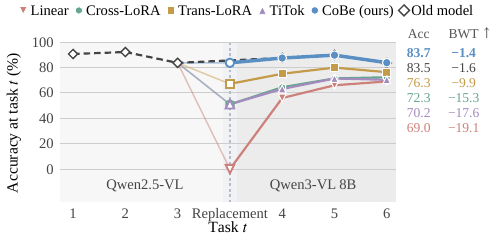}
    \caption{Qwen2.5-VL $\rightarrow$ Qwen3-VL 8B}
    \label{fig:trajectories-same-ucit-q3}
  \end{subfigure}\hfill
  \begin{subfigure}[t]{0.48\textwidth}
    \centering
    \includegraphics[width=\linewidth]{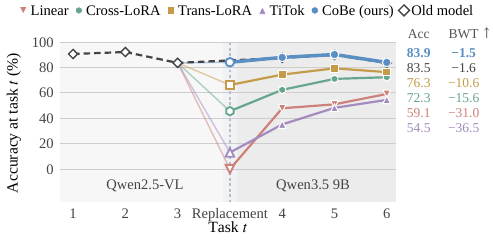}
    \caption{Qwen2.5-VL $\rightarrow$ Qwen3.5 9B}
    \label{fig:trajectories-same-ucit-q35}
  \end{subfigure}
  \par\vfill
  \begin{subfigure}[t]{0.48\textwidth}
    \centering
    \includegraphics[width=\linewidth]{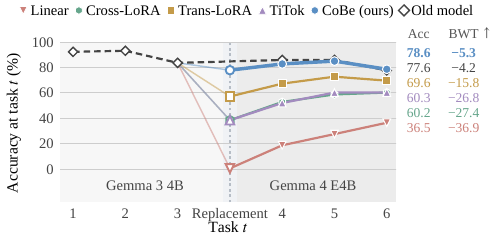}
    \caption{Gemma 3 4B $\rightarrow$ Gemma 4 E4B}
    \label{fig:trajectories-same-ucit-g3g4}
  \end{subfigure}\hfill
  \begin{subfigure}[t]{0.48\textwidth}
    \centering
    \includegraphics[width=\linewidth]{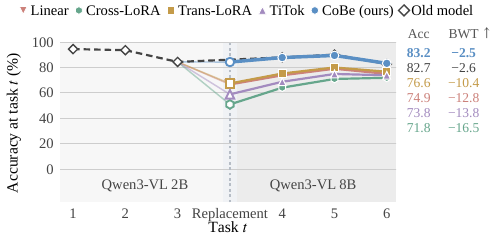}
    \caption{Qwen3-VL 2B $\rightarrow$ Qwen3-VL 8B}
    \label{fig:trajectories-same-ucit-q2q8}
  \end{subfigure}
  \par\vfill
  \begin{subfigure}[t]{0.48\textwidth}
    \centering
    \includegraphics[width=\linewidth]{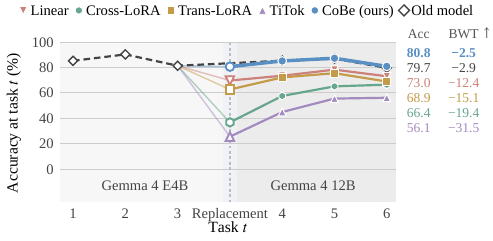}
    \caption{Gemma 4 E4B $\rightarrow$ Gemma 4 12B}
    \label{fig:trajectories-same-ucit-g4g12}
  \end{subfigure}\hfill
  \begin{subfigure}[t]{0.48\textwidth}
    \centering
    \includegraphics[width=\linewidth]{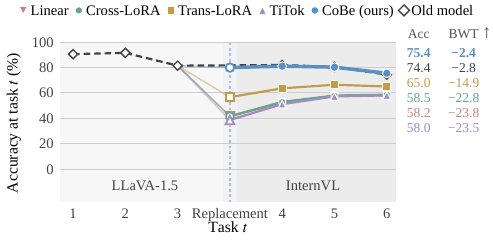}
    \caption{LLaVA-1.5 $\rightarrow$ InternVL}
    \label{fig:trajectories-same-ucit-lli}
  \end{subfigure}
  \par\vfill
  \begin{subfigure}[t]{0.48\textwidth}
    \centering
    \includegraphics[width=\linewidth]{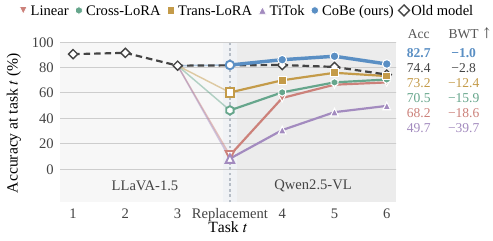}
    \caption{LLaVA-1.5 $\rightarrow$ Qwen2.5-VL}
    \label{fig:trajectories-same-ucit-lq25}
  \end{subfigure}\hfill
  \begin{subfigure}[t]{0.48\textwidth}
    \centering
    \includegraphics[width=\linewidth]{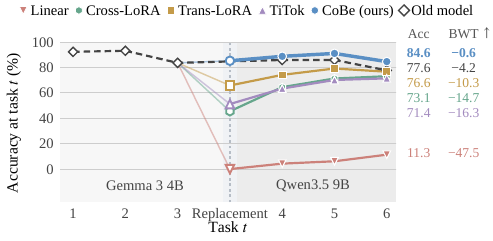}
    \caption{Gemma 3 4B $\rightarrow$ Qwen3.5 9B}
    \label{fig:trajectories-same-ucit-g3q35}
  \end{subfigure}
  \end{minipage}
  \caption{
    \textbf{Performance trajectory} (UCIT, SAME).
    Accuracy on tasks seen so far.
    Hollow markers denote replacement after task 3. Right: final Acc and BWT.
    (a)--(h) correspond to the eight model pairs of \cref{tab:swap-perpair}.
  }
  \label{fig:trajectories-same-ucit}
\end{figure*}

\begin{figure*}[p]
  \centering
  \begin{minipage}[t][0.77\textheight][s]{\textwidth}
  \begin{subfigure}[t]{0.48\textwidth}
    \centering
    \includegraphics[width=\linewidth]{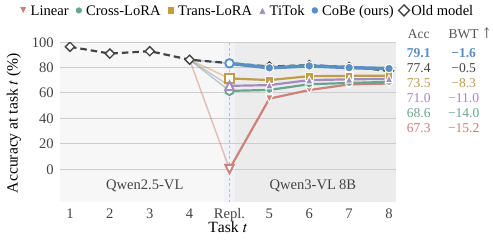}
    \caption{Qwen2.5-VL $\rightarrow$ Qwen3-VL 8B}
    \label{fig:trajectories-same-coin-q3}
  \end{subfigure}\hfill
  \begin{subfigure}[t]{0.48\textwidth}
    \centering
    \includegraphics[width=\linewidth]{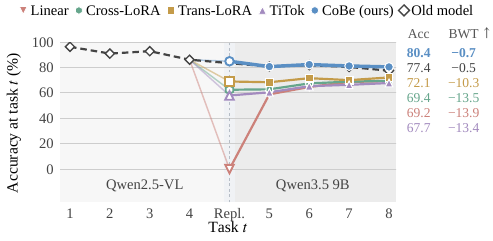}
    \caption{Qwen2.5-VL $\rightarrow$ Qwen3.5 9B}
    \label{fig:trajectories-same-coin-q35}
  \end{subfigure}
  \par\vfill
  \begin{subfigure}[t]{0.48\textwidth}
    \centering
    \includegraphics[width=\linewidth]{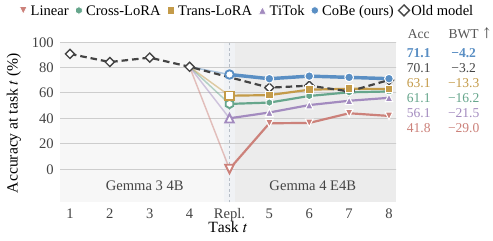}
    \caption{Gemma 3 4B $\rightarrow$ Gemma 4 E4B}
    \label{fig:trajectories-same-coin-g3g4}
  \end{subfigure}\hfill
  \begin{subfigure}[t]{0.48\textwidth}
    \centering
    \includegraphics[width=\linewidth]{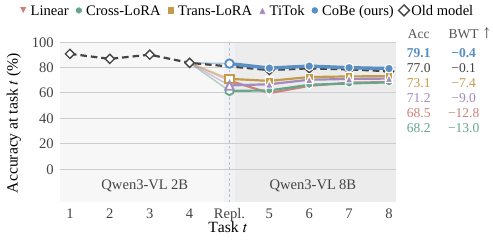}
    \caption{Qwen3-VL 2B $\rightarrow$ Qwen3-VL 8B}
    \label{fig:trajectories-same-coin-q2q8}
  \end{subfigure}
  \par\vfill
  \begin{subfigure}[t]{0.48\textwidth}
    \centering
    \includegraphics[width=\linewidth]{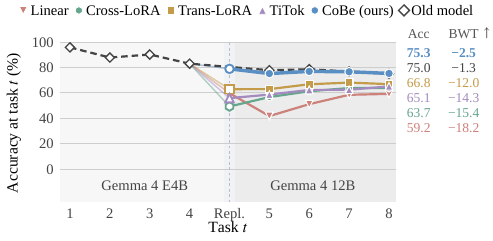}
    \caption{Gemma 4 E4B $\rightarrow$ Gemma 4 12B}
    \label{fig:trajectories-same-coin-g4g12}
  \end{subfigure}\hfill
  \begin{subfigure}[t]{0.48\textwidth}
    \centering
    \includegraphics[width=\linewidth]{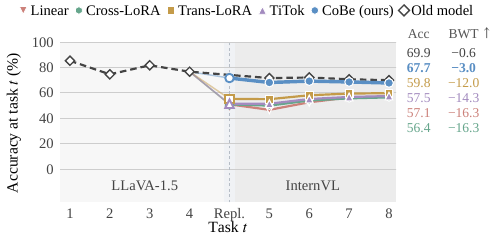}
    \caption{LLaVA-1.5 $\rightarrow$ InternVL}
    \label{fig:trajectories-same-coin-lli}
  \end{subfigure}
  \par\vfill
  \begin{subfigure}[t]{0.48\textwidth}
    \centering
    \includegraphics[width=\linewidth]{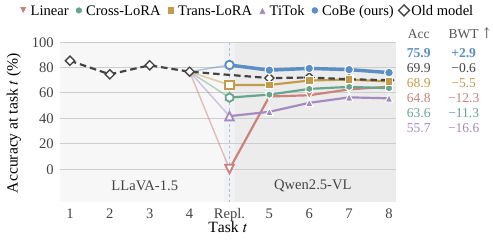}
    \caption{LLaVA-1.5 $\rightarrow$ Qwen2.5-VL}
    \label{fig:trajectories-same-coin-lq25}
  \end{subfigure}\hfill
  \begin{subfigure}[t]{0.48\textwidth}
    \centering
    \includegraphics[width=\linewidth]{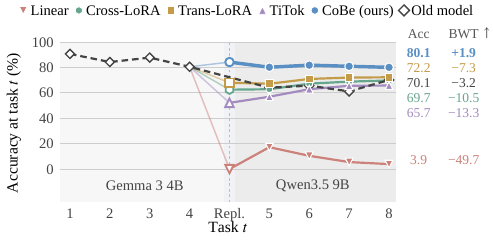}
    \caption{Gemma 3 4B $\rightarrow$ Qwen3.5 9B}
    \label{fig:trajectories-same-coin-g3q35}
  \end{subfigure}
  \end{minipage}
  \caption{
    \textbf{Performance trajectory} (CoIN, SAME).
    Accuracy on tasks seen so far.
    Hollow markers denote replacement after task 4. Right: final Acc and BWT.
    (a)--(h) correspond to the eight model pairs of \cref{tab:swap-perpair}.
  }
  \label{fig:trajectories-same-coin}
\end{figure*}

\begin{figure*}[p]
  \centering
  \begin{minipage}[t][0.77\textheight][s]{\textwidth}
  \begin{subfigure}[t]{0.48\textwidth}
    \centering
    \includegraphics[width=\linewidth]{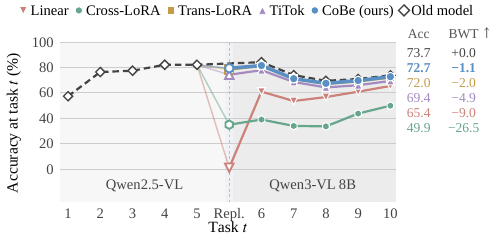}
    \caption{Qwen2.5-VL $\rightarrow$ Qwen3-VL 8B}
    \label{fig:trajectories-same-trigap-q3}
  \end{subfigure}\hfill
  \begin{subfigure}[t]{0.48\textwidth}
    \centering
    \includegraphics[width=\linewidth]{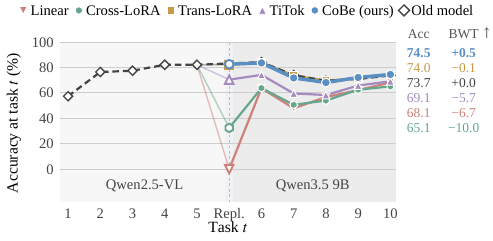}
    \caption{Qwen2.5-VL $\rightarrow$ Qwen3.5 9B}
    \label{fig:trajectories-same-trigap-q35}
  \end{subfigure}
  \par\vfill
  \begin{subfigure}[t]{0.48\textwidth}
    \centering
    \includegraphics[width=\linewidth]{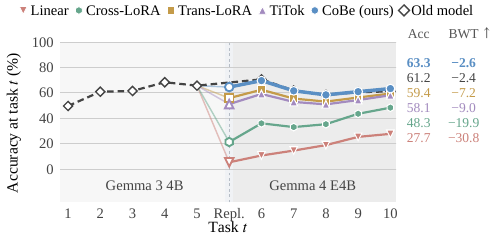}
    \caption{Gemma 3 4B $\rightarrow$ Gemma 4 E4B}
    \label{fig:trajectories-same-trigap-g3g4}
  \end{subfigure}\hfill
  \begin{subfigure}[t]{0.48\textwidth}
    \centering
    \includegraphics[width=\linewidth]{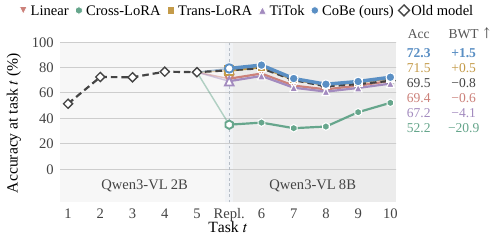}
    \caption{Qwen3-VL 2B $\rightarrow$ Qwen3-VL 8B}
    \label{fig:trajectories-same-trigap-q2q8}
  \end{subfigure}
  \par\vfill
  \begin{subfigure}[t]{0.48\textwidth}
    \centering
    \includegraphics[width=\linewidth]{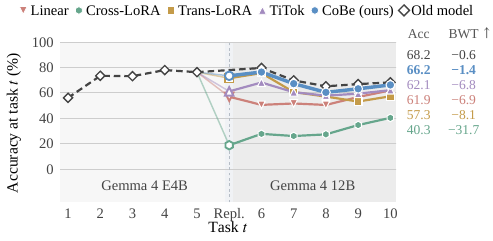}
    \caption{Gemma 4 E4B $\rightarrow$ Gemma 4 12B}
    \label{fig:trajectories-same-trigap-g4g12}
  \end{subfigure}\hfill
  \begin{subfigure}[t]{0.48\textwidth}
    \centering
    \includegraphics[width=\linewidth]{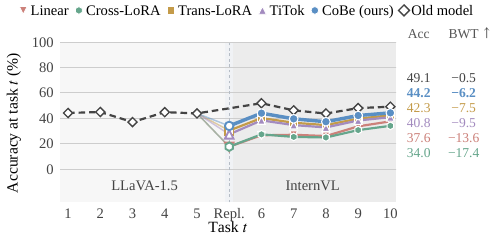}
    \caption{LLaVA-1.5 $\rightarrow$ InternVL}
    \label{fig:trajectories-same-trigap-lli}
  \end{subfigure}
  \par\vfill
  \begin{subfigure}[t]{0.48\textwidth}
    \centering
    \includegraphics[width=\linewidth]{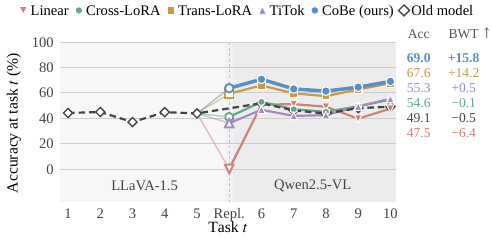}
    \caption{LLaVA-1.5 $\rightarrow$ Qwen2.5-VL}
    \label{fig:trajectories-same-trigap-lq25}
  \end{subfigure}\hfill
  \begin{subfigure}[t]{0.48\textwidth}
    \centering
    \includegraphics[width=\linewidth]{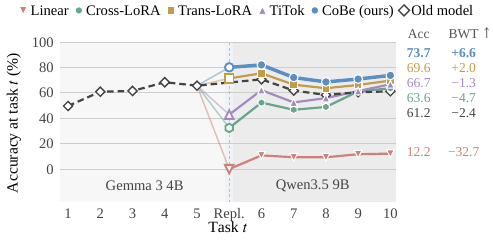}
    \caption{Gemma 3 4B $\rightarrow$ Qwen3.5 9B}
    \label{fig:trajectories-same-trigap-g3q35}
  \end{subfigure}
  \end{minipage}
  \caption{
    \textbf{Performance trajectory} (TriGap, SAME).
    Accuracy on tasks seen so far.
    Hollow markers denote replacement after task 5. Right: final Acc and BWT.
    (a)--(h) correspond to the eight model pairs of \cref{tab:swap-perpair}.
  }
  \label{fig:trajectories-same-trigap}
\end{figure*}
\endgroup

\clearpage
\input{tabs/supp-metrics}

\end{document}